\documentclass{article}

\usepackage[preprint]{cpal_2027}
\makeatletter\renewcommand{\@noticestring}{Preprint.}\makeatother

\usepackage{url}
\usepackage{amsmath}
\usepackage{amssymb}
\usepackage{booktabs}
\usepackage{enumitem}
\usepackage{graphicx}
\usepackage{wrapfig}
\usepackage[hidelinks]{hyperref}

\title{An empirical analysis of what dimensionality reduction preserves as the intrinsic dimension increases}

\author{%
  \begin{tabular}[t]{c}
    Fuyin Lai\\
    Ghent University\\
    \texttt{fuyin.lai@ugent.be}
  \end{tabular}
  \hspace{3em}
  \begin{tabular}[t]{c}
    Jefrey Lijffijt\\
    Ghent University\\
    \texttt{jefrey.lijffijt@ugent.be}
  \end{tabular}
}

\usepackage[normalem]{ulem}
\usepackage{xcolor}
\usepackage{placeins}
\usepackage{float}
\begin{document}

\maketitle

\begin{abstract}
Dimensionality reduction methods are widely used to visualize high-dimensional data in two dimensions, and the clusters, distances, and overall layout seen in the resulting embedding are often interpreted as properties of the data.
This reading is justified only as far as the embedding preserves these properties.
What an embedding preserves is usually attributed to the method: neighbor embeddings (NE) such as t-SNE, UMAP and PaCMAP are regarded as preserving local neighborhoods relatively well, and PCA as preserving global structure relatively well.
The role of the data itself, and in particular its intrinsic dimension (ID)---the dimension of the manifold from which the data are sampled---has rarely been examined systematically.
We embed six manifolds of different shape (flat, curved or closed) whose ID can be set freely, with ID from $2$ to $128$, using three NE methods and PCA, and measure how much local and global structure each embedding preserves.
All methods lose local and global structure as the ID increases. The ID and method determine what remains, more strongly than the shape of the data.
The local structure preservation depends on the ID more than on the manifold shape.
Global structure preservation is set by the shape of the manifold at low ID and by the method at high ID.
At high ID, each method gives the same layout for every manifold, a disk for NE and a Gaussian blob for PCA, and this layout keeps at most one kind of global information: how central each point is for t-SNE and PaCMAP, two projection directions for PCA, and almost nothing for UMAP, which we trace to UMAP's negative sampling scheme.
We conclude that the ID affects both what an embedding preserves and what it looks like, so that differences between the embeddings of different data sets may reflect differences in ID rather than in shape.
\end{abstract}

\section{Introduction}
\label{sec:introduction}

Dimensionality reduction (DR) is a standard tool for visualizing high-dimensional data.
In fields such as single-cell genomics \citep{becht2019umap, kobak2019art}, two-dimensional embeddings are usually used to look for patterns in the data, such as clusters, trajectories and the overall layout of the data, and what is seen in such an embedding is often taken as a property of the data \citep{wattenberg2016use, chari2023specious}.

It is generally accepted that DR inevitably loses information and that different methods, by their design, preserve different parts of it.
Principal component analysis (PCA) \citep{pearson1901lines, jolliffe2002principal} keeps the two directions of largest variance and is regarded as preserving global structure relatively well \citep{kobak2021initialization}.
Neighbor embedding (NE) methods, such as t-SNE \citep{vandermaaten2008tsne}, UMAP \citep{mcinnes2018umap} and PaCMAP \citep{wang2021pacmap}, build a $k$-nearest-neighbor graph of the data and arrange the points so that neighbors in the data remain close; they are regarded as preserving local neighborhoods relatively well.

The data themselves are another important input for DR, yet their effect on what an embedding preserves has rarely been examined systematically.
We study one basic property of the data, its \emph{intrinsic dimension} (ID), the dimension of the manifold from which the data are sampled \citep{bac2021}.
The ID counts the degrees of freedom that the data actually have and is thus a basic measure of how parsimonious they are; a two-dimensional embedding is an extreme compression, and we ask how much of the data it can keep as they become less parsimonious.
We use data whose ID and \emph{shape}, by which we mean the geometry of the manifold apart from its ID, such as whether it is flat, curved or closed, can be controlled separately.
We take six manifold families from scikit-dimension \citep{bac2021} whose ID can be set freely, sample them at IDs from $2$ to $128$, and embed them in two dimensions with t-SNE, UMAP, PaCMAP and PCA.
We measure local structure with the neighbor overlap, which counts exact neighbors, and MRRE missing, which also credits neighbors that stay nearby, and global structure with the Pearson correlation of pairwise distances (Section~\ref{sec:setup}).

We find that all methods lose both local and global structure as the ID increases, and the remaining structure depends more on the ID and method than the shape of the data. Our main findings are:
\begin{itemize}[leftmargin=*]
  \item \textbf{How much local structure is preserved depends on the ID but hardly on the shape} (Section~\ref{sec:local}).
  We explain why different manifolds hardly matter for the local measures, for different reasons at low and high ID, and why the NE methods lose neighbor overlap more slowly than PCA.
  \item \textbf{What global structure is preserved is set by the manifold at low ID and by the method at high ID} (Section~\ref{sec:global}).
  We explain how different manifolds influence the preserved global structure at low ID, show and explain why at high ID each method gives its own layout, whatever the manifold, and identify the kind of global information this layout keeps for each method.
  \item \textbf{UMAP's allocation of negative samples removes the remaining global information} (Section~\ref{sec:shape_limit}).
  UMAP draws its negative samples per edge of the neighbor graph; drawing the same number per point restores the global information to the level of t-SNE.
\end{itemize}
Taken together, these findings show that the ID affects both what an embedding preserves and what it looks like.
Differences in quality or appearance between the embeddings of different data sets may therefore reflect differences in ID rather than in shape: a lower local measure may come from a higher ID, and at high ID manifolds of different shape give embeddings that look alike (Section~\ref{sec:discussion}).

\section{Related work}
\label{sec:related_work}

\paragraph{What DR methods preserve.}
That DR becomes harder as the intrinsic dimension grows has long been known: the crowding problem of t-SNE describes how high-dimensional neighborhoods cannot be placed in the plane \citep{vandermaaten2008tsne}, and distance concentration weakens the similarities on which stochastic neighbor embedding relies, which motivated shift-invariant similarities \citep{lee2011shift}; multi-scale similarities aim to preserve local and global structure together \citep{lee2015multiscale}.
Work on what DR methods preserve has taken two approaches.
One varies the method: \citet{bohm2022attraction} tuned the balance between attraction and repulsion in NE methods and found that it sets a trade-off between local and global structure.
The other compares methods on many real data sets: \citet{espadoto2021toward} compared $44$ DR methods on $18$ data sets.
In real data, however, the ID and the shape vary together, so how the ID itself affects what DR methods preserve remains unclear.
We keep the methods fixed and vary only the ID, separately for each shape.

\paragraph{Intrinsic dimension.}
Many methods estimate the ID of data, among them the maximum-likelihood estimator \citep{levina2004maximum} and TwoNN \citep{facco2017estimating}.
Their number reflects that the ID has no single operational definition, and each estimator rests on a different one: the number of directions in which the data vary strongly, the rate at which the number of neighbors grows with the radius, or the ratio of the distances to the first two neighbors \citep{camastra2016intrinsic}.
We use the dimension of the manifold from which the data are sampled \citep{bac2021}.
This is also the ID of the benchmark manifolds that have been proposed to test the estimators \citep{hein2005, rozza2012, campadelli2015}, and we use these manifolds for a different purpose: to vary the ID for each shape and see how DR methods respond.

\paragraph{Reading embeddings.}
Two-dimensional embeddings are easily misread: t-SNE can show structure in random data \citep{wattenberg2016use}, and embeddings of single-cell data distort neighborhoods \citep{chari2023specious}.
These studies show by example that an embedding can mislead; we show that what an embedding preserves changes systematically with the ID.

\section{Experimental setup}
\label{sec:setup}
\begin{figure}[t]
  \centering
  \includegraphics[width=\textwidth]{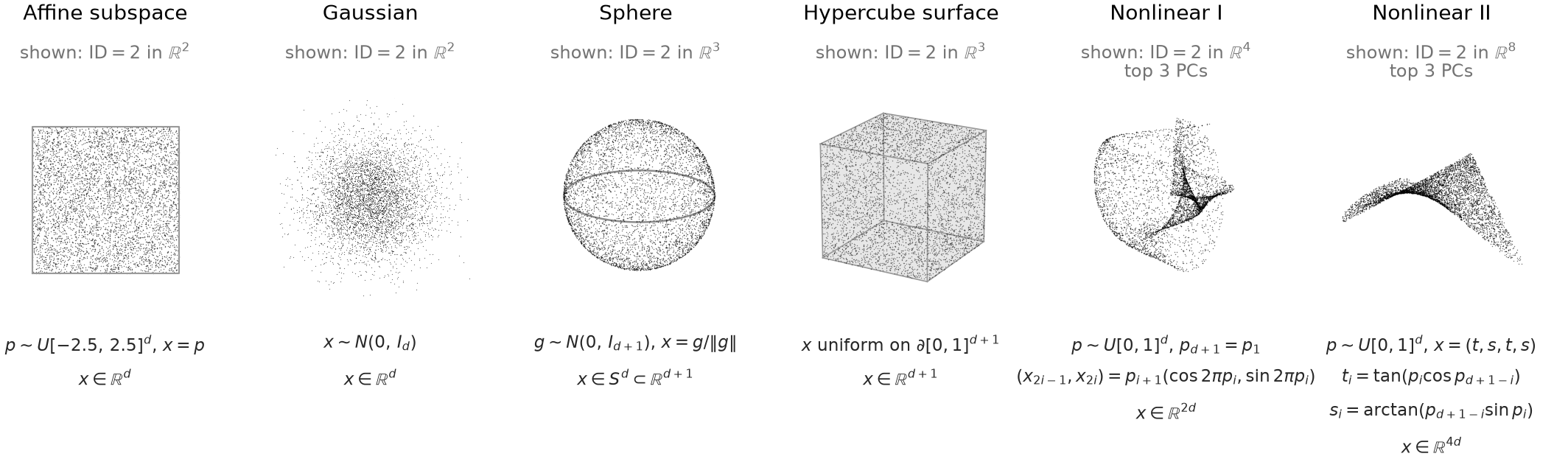}
  \caption{The six manifold families, each shown at $\mathrm{ID} = 2$; in the formulas, $d$ denotes the ID.}
  \label{fig:data_manifolds}
\end{figure}

We embed six manifold families (Figure~\ref{fig:data_manifolds}), each at $13$ IDs, in two dimensions with three NE methods (t-SNE, UMAP and PaCMAP, each run with three random seeds) and with PCA, and evaluate every embedding with two local and one global quality measure.\footnote{Code: \url{https://github.com/Laughing1999/dr-intrinsic-dimension}}

\paragraph{Data.}
We use six manifold families from scikit-dimension \citep{bac2021}, which originate from benchmarks for ID estimation \citep{hein2005, rozza2012, campadelli2015} and whose ID can be set freely: an affine subspace, an isotropic Gaussian, a sphere, the surface of a hypercube, and two nonlinear manifolds, which we call nonlinear manifold I and II.
Figure~\ref{fig:data_manifolds} shows each family at $\mathrm{ID} = 2$ together with its formula, and Appendix~\ref{sec:appendix_manifolds} lists further properties of each family.
We exclude the two other such families, whose nominal ID does not describe the data.\footnote{The estimated ID of the paraboloid stops increasing above a nominal ID of about $16$, and Campadelli $\beta$ concentrates almost all of its points in a dense core, so that its density varies together with the ID.}
For each family we create data sets at $13$ IDs between $2$ and $128$, spaced approximately evenly on a logarithmic scale ($\mathrm{ID} \in \{2, 3, 4, 6, 8, 12, 16, 24, 32, 48, 64, 96, 128\}$), each with $n = 5000$ points.
We repeat the experiment for $n$ between $2500$ and $100\,000$: the trends with the ID are unchanged, but the neighbor overlap of UMAP and PaCMAP falls at lower ID as $n$ grows, whereas that of t-SNE hardly changes (Appendix~\ref{sec:appendix_nsweep}).

\paragraph{Methods.}
t-SNE, UMAP and PaCMAP are run with openTSNE~1.0.4, umap-learn~0.5.12 and pacmap~0.9.1 with their default parameters (t-SNE: perplexity $30$; UMAP: $15$ neighbors, minimum distance $0.1$), each with three random seeds.

The only exception is PaCMAP, for which we switch off the default PCA preprocessing of the data to $100$ dimensions (PCA initialization is kept), since for our noise-free data it would discard structure at IDs above $100$.
PCA is computed with scikit-learn~1.9.1; it is deterministic and is run once.

\paragraph{Measures.}
We select the quality measures from the $26$ label-free ones collected by \citet{bae2025metric}, who show that measures of different design can behave alike.
Following this observation, we group the measures by how similarly they rank DR methods on $30$ data sets independent of this study (Appendix~\ref{sec:appendix_selection}), keep the groups whose measures suit manifolds without clusters and with uniform or smoothly varying density, and take one measure from each: the neighbor overlap and MRRE missing as local measures, and the Pearson correlation of pairwise distances as a global measure.

The neighbor overlap $Q_{\mathrm{NX}}(k)$ \citep{lee2009quality} counts the exact neighbors that are kept,
\begin{equation}
  Q_{\mathrm{NX}}(k) = \frac{1}{n} \sum_{i=1}^{n} \frac{\lvert N_k^X(i) \cap N_k^Y(i) \rvert}{k},
\end{equation}
where $N_k^X(i)$ and $N_k^Y(i)$ are the $k$ nearest neighbors of point $i$ in the data and in the embedding, and $k = 30$ throughout.
The $k$ nearest neighbors are a meaningful target at every ID we consider: although distances concentrate at high ID, a random perturbation of each point by $5\,\%$ of the median distance to its $30$th nearest neighbor leaves $88$ to $94\,\%$ of them unchanged even at $\mathrm{ID} = 128$ (Appendix~\ref{sec:appendix_knn_stab}).

MRRE missing also credits neighbors that stay nearby: for the $k$ nearest neighbors of each point in the data, it compares their ranks in the data and in the embedding,
\begin{equation}
  M_k = 1 - \frac{1}{n\,C_k} \sum_{i=1}^{n} \sum_{j \in N_k^X(i)} \frac{\lvert \rho^Y_{ij} - \rho^X_{ij} \rvert}{\rho^X_{ij}}, \qquad C_k = \sum_{l=1}^{k} \frac{\lvert n - 2l + 1 \rvert}{l},
\end{equation}
where $\rho^X_{ij}$ and $\rho^Y_{ij}$ are the ranks of point $j$ among the neighbors of point $i$ in the data and in the embedding (rank $1$ for the nearest), and $C_k$ normalizes the error.

The Pearson correlation of pairwise distances is computed over all pairs $i < j$,
\begin{equation}
  \label{eq:pearson}
  P = \frac{\sum_{i<j} (d^X_{ij} - \bar d^X)(d^Y_{ij} - \bar d^Y)}{\sqrt{\sum_{i<j} (d^X_{ij} - \bar d^X)^2}\,\sqrt{\sum_{i<j} (d^Y_{ij} - \bar d^Y)^2}},
\end{equation}
where $d^X_{ij}$ and $d^Y_{ij}$ are the distances between points $i$ and $j$ in the data and in the embedding, and $\bar d^X$ and $\bar d^Y$ their means over all pairs.
For all three measures, higher values indicate better preservation, with a maximum of $1$.
Since the measures become small at high ID, we compare each with its expected value for a random embedding of independent Gaussian points in the plane: $k/(n-1) \approx 0.006$ for the neighbor overlap, $0.50$ for MRRE missing and $0$ for the Pearson correlation (derivation in Appendix~\ref{sec:appendix_baselines}). 

\section{Local structure}
\label{sec:local}

We now analyze how the local measures change as the ID increases and how the methods compare.

\begin{figure}[t]
  \centering
  \includegraphics[width=\textwidth]{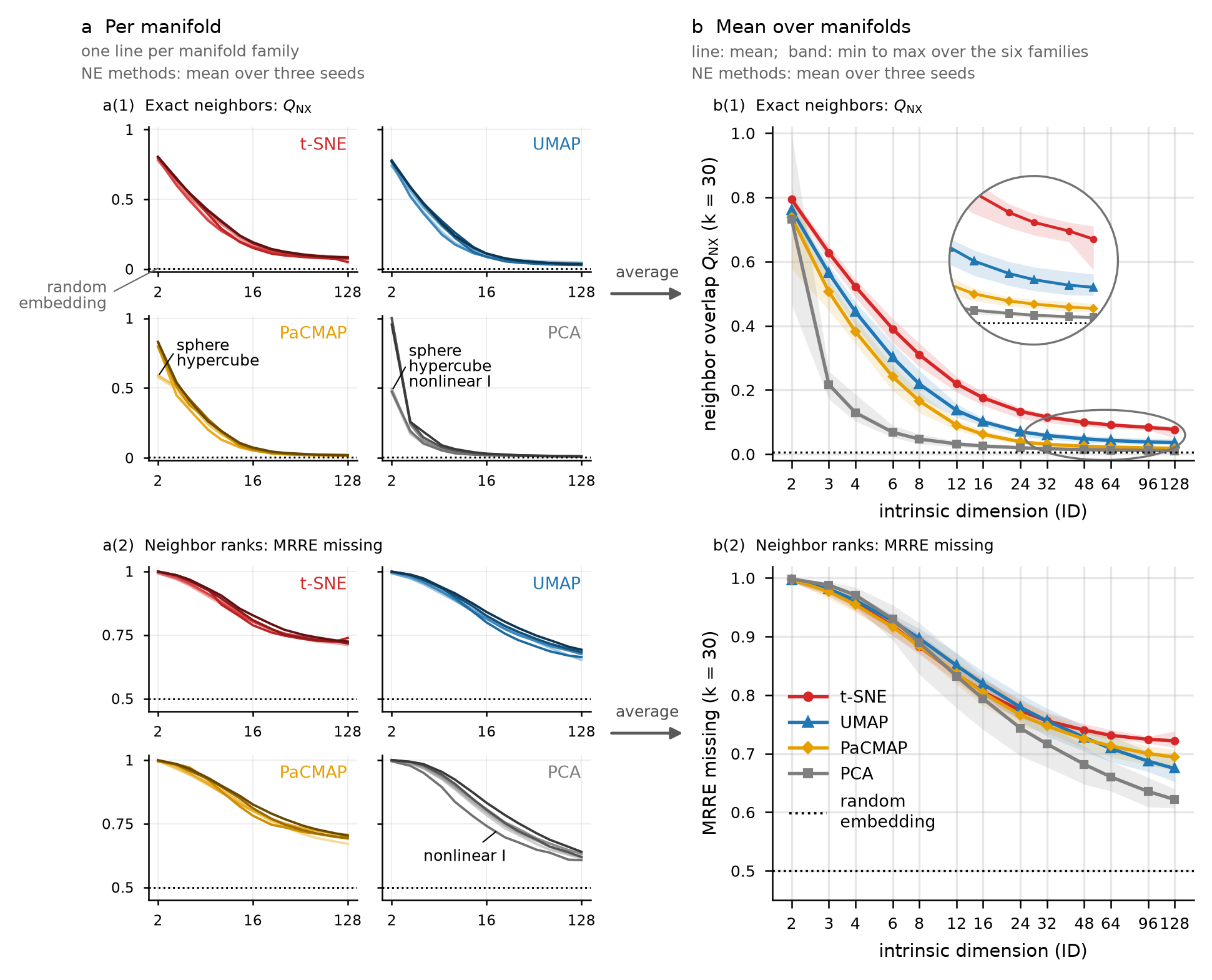}
  \caption{Local quality measures ($Q_{\mathrm{NX}}$ and MRRE missing) versus the intrinsic dimension: (a)~per manifold, for each method; (b)~mean over the six manifolds (band: minimum to maximum); the circle magnifies $Q_{\mathrm{NX}}$ for $\mathrm{ID} \ge 24$. The NE methods are averaged over three seeds.}
  \label{fig:local}
\end{figure}

\subsection{Local measures fall with the ID nearly independently of the manifold}
\label{sec:local_shape}
Neighbor overlap and MRRE missing are shown in Figure~\ref{fig:local}a(1) and~\ref{fig:local}a(2).
Both show that the local measures of every method fall with the ID on all six manifolds and nearly coincide, apart from a few exceptions at $\mathrm{ID} = 2$ and PCA on nonlinear manifold~I, discussed below.
A likely reason for the fall is the crowding problem \citep{vandermaaten2008tsne}: the higher the ID, the more neighbors a point has in independent directions, and the harder it is to keep them all close in two dimensions.

\paragraph{At low ID}
the six manifold curves nearly coincide in the t-SNE and UMAP panels of Figures~\ref{fig:local}a(1) and~\ref{fig:local}a(2).
We interpret this from both the neighbor structure of the data, how each point and its $k$ nearest neighbors are arranged, and its non-neighbor structure---how the rest of the manifold is arranged relative to them.
A local PCA check shows that the neighborhood of each point is close to a flat patch of $\mathbb{R}^{\mathrm{ID}}$ (Appendix~\ref{sec:appendix_flat}), which suggests that the neighbor structure is nearly the same on all manifolds.
The non-neighbor structure is different between the manifolds, but its effect on the local measures is small and similar on all of them.
To test this, we remove most of the non-neighbor structure from the data and check whether this changes the differences between the manifolds: we pick a random point, take its $1000$ nearest neighbors as a patch, and run the DR method on this patch alone.
The experiment supports our explanation: at $\mathrm{ID} = 4$, for example, the neighbor overlap of t-SNE rises slightly overall (by $0.04$ to $0.05$), but the small differences between the manifolds remain unchanged (Appendix~\ref{sec:appendix_patch}).

PaCMAP and PCA are different: the non-neighbor structure affects their neighbor overlap more strongly, and differently on different manifolds.
At $\mathrm{ID} = 2$, for example, they bring points from the other side of a closed or winding manifold, such as the sphere, into the neighborhoods, which lowers the starting points of several curves in the PaCMAP and PCA panels of Figure~\ref{fig:local}a(1).
We test this on patches that contain no points from the other side (Appendix~\ref{sec:appendix_patch}): there, the spread of the neighbor overlap over the families drops from $0.40$ to $0.19$ for PCA and from $0.11$ to $0.02$ for PaCMAP.
The MRRE missing of both methods, in contrast, is hardly lowered by these points (PaCMAP and PCA panels of Figure~\ref{fig:local}a(2)), because the points push the true neighbors only just beyond rank $k$ (Appendix~\ref{sec:appendix_pca_mrre}): at $\mathrm{ID} = 2$, at most $2\,\%$ of the true neighbors move beyond rank $500$ for PaCMAP and $1\,\%$ for PCA.
The neighbor overlap counts these neighbors as lost, whereas MRRE missing penalizes them only according to how far their rank moves, which is little.

\paragraph{At high ID}
a new effect appears: the concentration of distances \citep{hall2005geometric, lee2011shift}.
The farthest points are hardly farther away than the nearest neighbors: at $\mathrm{ID} = 48$, nearly all pairs of points are at most $1.5$ times as far apart as a point and its $30$th nearest neighbor (Appendix~\ref{sec:appendix_manifolds}).
Therefore the explanation we used for low ID no longer holds, and we take instead the perspective of the distances, from which the neighbor graph is built.

The neighbor graph used by the NE methods depends on the data only through the distances, so differences between the manifolds can enter it only through them.
The squared distance between two points can be written as $\lVert x_i - x_j \rVert^2 = r_i^2 + r_j^2 - 2\,\langle x_i, x_j \rangle$.
The first term depends only on each point itself, that is, on how far it lies from the center of the data; the relative fluctuation of the second term, the inner product, depends on the number of directions over which the variance spreads: the more directions, the closer two points are to orthogonal and the smaller this fluctuation.

The distance of the points to the center has only a small effect on the local measures, as the sphere shows: all its points have the same distance to the center, yet its local measures at high ID are nearly the same as those of the other families (Figure~\ref{fig:local}a).
Its effect lies mainly in the global structure, which we discuss in detail in Section~\ref{sec:shape_limit}.
The second term, through the number of directions over which the variance spreads, has a small effect on the NE methods but a larger one on PCA, especially in MRRE missing (Figure~\ref{fig:local}a(2)).
For PCA, nonlinear manifold~I lies clearly below the other manifolds.
A likely reason is that the less variance PCA keeps in its two directions, the worse its local measures: the variance of nonlinear manifold~I spreads over about $2\,\mathrm{ID}$ directions instead of about $\mathrm{ID}$ (Appendix~\ref{sec:appendix_manifolds}), so two directions keep only about half as much variance (Appendix~\ref{sec:appendix_spectrum}).

\subsection{NE methods lose neighbor overlap slower than PCA as the ID increases}
\label{sec:local_compare}

In the neighbor overlap, all methods start from similar values at $\mathrm{ID} = 2$, but PCA loses the neighbors quickly from the start, whereas the NE methods lose them gradually (Figure~\ref{fig:local}b(1)).
From $\mathrm{ID} = 3$ on, all three NE methods are above PCA on every family, and this holds for every $n$ we tested (Appendix~\ref{sec:appendix_nsweep}).
Among the NE methods, t-SNE stays above UMAP and UMAP above PaCMAP.
In MRRE missing the three NE methods are close to each other; PCA is slightly better at low ID but below all three at high ID (Figure~\ref{fig:local}b(2)).
However, for UMAP, this advantage at high ID shrinks as $n$ grows, and at $n = 100\,000$ UMAP falls below PCA (Appendix~\ref{sec:appendix_nsweep}).

\paragraph{Why the NE methods lose neighbor overlap slower than PCA.}
The advantage of the NE methods in the neighbor overlap likely stems from the objectives of the methods.
PCA projects the data onto the two orthonormal directions of largest variance, which keeps as much of the sum of all squared pairwise distances as possible \citep{jolliffe2002principal}; which points are neighbors plays no role.
The NE methods, on the other hand, combine an attractive force between neighbors in the $k$-nearest-neighbor graph of the data with a repulsive force between all points \citep{bohm2022attraction}; they differ in the kernels of the two forces and in how the repulsion is computed \citep{vandermaaten2008tsne, mcinnes2018umap, wang2021pacmap}.
Since the attraction acts between neighbors (PaCMAP also attracts some non-neighbors, but only early in its optimization \citep{wang2021pacmap}), whereas the repulsion acts between all pairs, the optimization tries to keep the neighbors together.

The two designs thus react differently to a growing ID: PCA discards a growing share of the directions unaware of point neighborhoods, whereas the NE methods keep pulling the neighbors together and lose them due to the two-dimensional crowding, so their neighbor overlap falls slower.

\paragraph{Why PCA does well in MRRE missing at low ID.}
The relatively good MRRE missing of PCA at low ID comes from the design of PCA and from what MRRE measures.
Since an orthogonal projection never increases distances, the true neighbors of a point stay close to it in the embedding; points from the other side of the manifold that are projected close to a point push its true neighbors only just beyond rank $k$, which MRRE missing penalizes only slightly (Section~\ref{sec:local_shape}).
PCA therefore loses neighbor overlap but keeps most of MRRE missing at low ID.

At high ID, in contrast, many directions are discarded, and points from far away are projected close by, so the true neighbors, though still close, are pushed back in rank and MRRE missing falls too.

\section{Global structure}
\label{sec:global}

In this section, we review global structure preservation across manifolds and methods.

\begin{figure}[t]
  \centering
  \includegraphics[width=\textwidth]{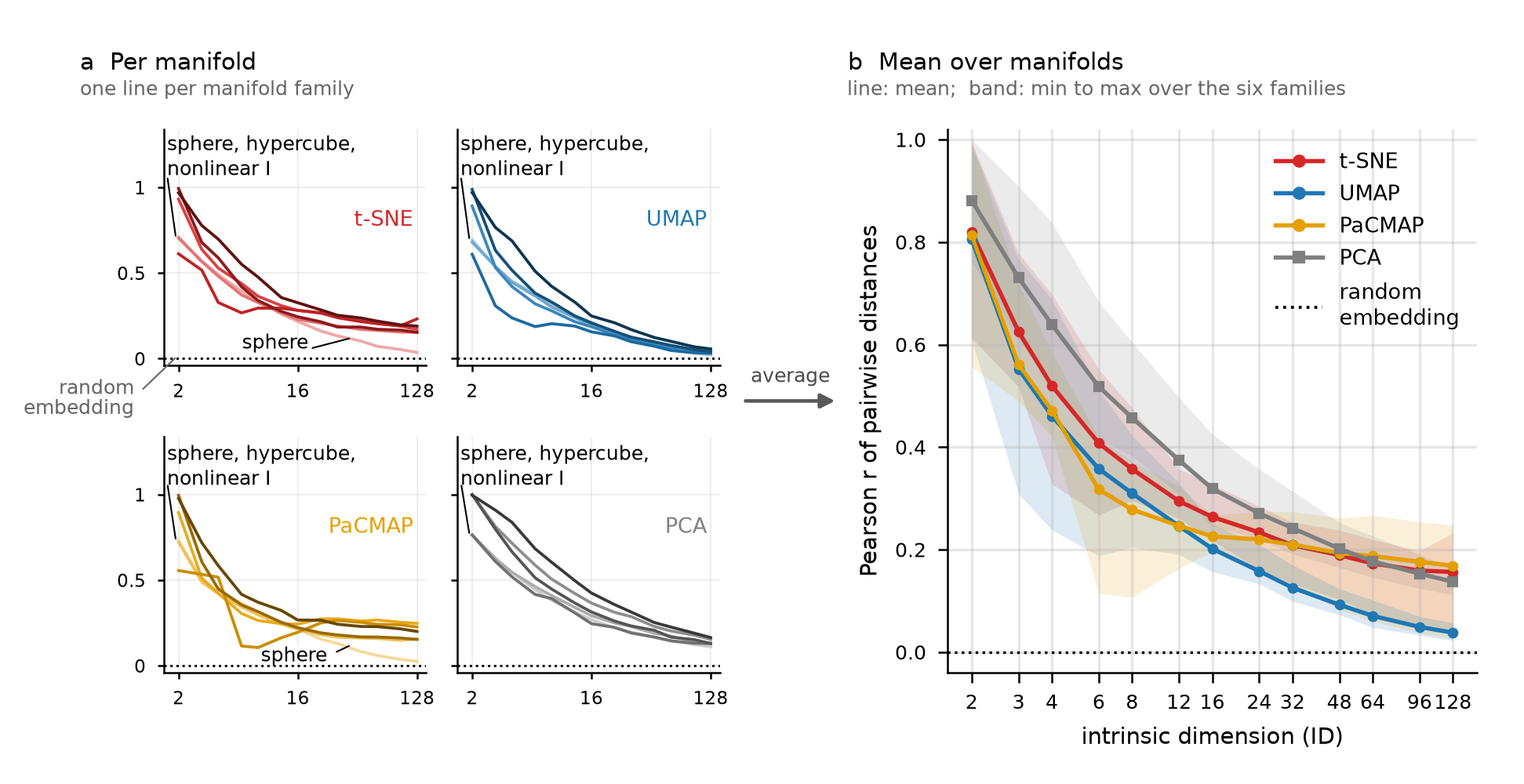}
  \caption{Pearson correlation of pairwise distances versus the intrinsic dimension: (a)~per manifold, for each method; (b)~mean over the six manifolds. The NE methods are averaged over three seeds.}
  \label{fig:global}
\end{figure}

\subsection{The global measure falls with the ID and depends on the manifold}
\label{sec:global_measures}

Figure~\ref{fig:global}a shows that the global measure of every method falls with the ID on all six manifolds.
Unlike the local measures, the curves of the manifolds are clearly separated at low ID: at $\mathrm{ID} = 2$, the sphere, hypercube and nonlinear manifold~I lie below the other manifolds for every method.
As the ID grows, the curves of the manifolds converge, except for the sphere in the t-SNE and PaCMAP panels.
We explain the separation at low ID and the convergence at high ID below.

\paragraph{At low ID}
the differences between the manifolds have a geometric reason.
A flat manifold can be laid out in the plane as-is, without changing its distances.
A closed manifold cannot: its embedding must be torn or folded \citep{matousek2008using, lee2007nonlinear}, so that either distant points are brought close together, as by PCA, or nearby points are torn apart, as by t-SNE.
Nonlinear manifold~I is not closed, but its coordinates wind through a full turn as its parameters vary, so it cannot be flattened without overlap either.
To check this, we compare the sphere with a flat manifold, the affine subspace, on the Pearson correlation within the nearest and within the farthest quarter of the pairs: for t-SNE at $\mathrm{ID} = 2$, the correlation is $0.62$ and $0.11$ on the sphere, but $0.96$ in both quarters on the affine subspace (Appendix~\ref{sec:appendix_band}).
The loss on the sphere thus lies in the distant pairs, as expected if it comes from the closed shape.

\paragraph{At high ID}
the concentration of distances leaves no points that are truly far apart, so the explanation for low ID no longer applies.
Instead, each method keeps mainly one kind of global information (Section~\ref{sec:shape_limit}), and the manifolds differ in the global measure mainly insofar as they differ in this information, so the curves in Figure~\ref{fig:global}a converge.
The exception is the sphere, on which all points are equally central, so that t-SNE and PaCMAP keep almost nothing on it.

\paragraph{Between the methods.}
In Figure~\ref{fig:global}b, PCA has the highest global measure at most IDs, but is overtaken by t-SNE and PaCMAP at high ID; this holds for every $n$ we tested, although the ID at which it happens decreases as $n$ grows (Appendix~\ref{sec:appendix_nsweep}); the common view that PCA preserves global structure better than the NE methods thus does not hold at every ID.

\subsection{At high ID, each method gives its own layout, which keeps at most one kind of global information}
\label{sec:shape_limit}

\begin{figure}[t]
  \centering
  \includegraphics[width=\textwidth]{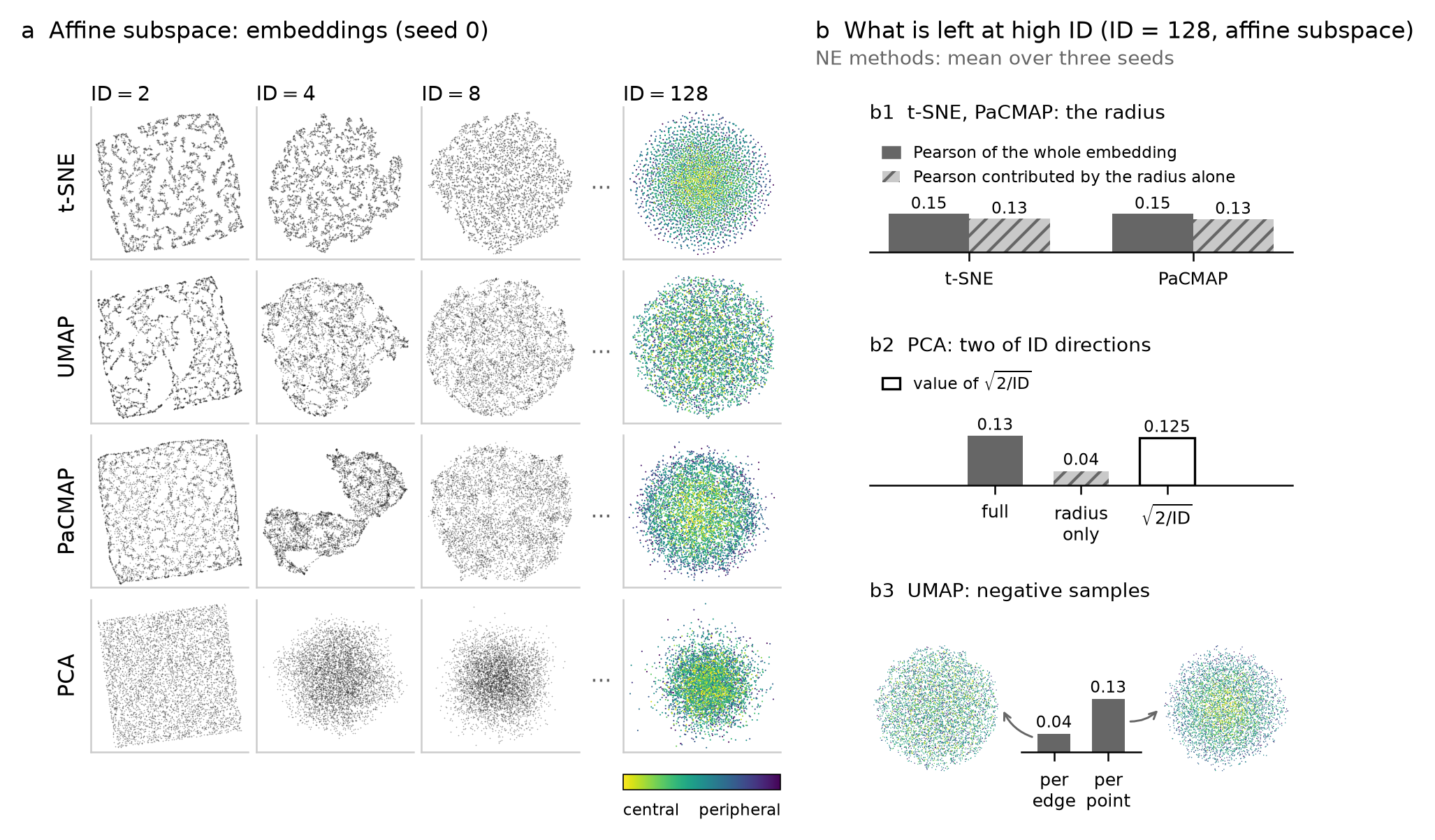}
  \caption{(a)~Embeddings of the affine subspace. At $\mathrm{ID} = 128$, points are colored by their mean distance to all other points in the data. (b)~Pearson correlation showing what is left for different DR methods at high ID. (b1)~t-SNE and PaCMAP: mainly the radius is preserved. (b2)~PCA: mainly two of the ID directions are preserved. (b3)~UMAP: little is preserved; changing its negative sampling recovers part of it.}
  \label{fig:global_shape}
\end{figure}

Figure~\ref{fig:global_shape}a shows the embeddings of the affine subspace.\footnote{We show the affine subspace as a representative case whose embeddings are the simplest to follow.
The other families lead to the same conclusion (Appendix~\ref{sec:appendix_shape}, Figures~\ref{fig:shape_gauss} to~\ref{fig:shape_campn}).}
As the ID increases, they no longer reflect the shape of the manifold and converge to a layout that depends only on the method: by $\mathrm{ID} = 8$ the NE embeddings are roughly round and PCA gives a Gaussian-like blob, dense at the center and sparse towards the edge.
Once the embedding has reached this layout, the manifolds can no longer be told apart by eye.
We now explain why the embeddings converge to these layouts.

\paragraph{Why PCA gives a Gaussian blob.}
This is what a theorem of \citet{diaconis1984asymptotics} predicts.
Consider $n$ centered points in $\mathbb{R}^p$, with $n$ and $p$ tending to infinity, and assume that most points have nearly the same length, and most pairs of points are nearly orthogonal.
Then, for a random direction, the distribution of the points projected onto it is close to a normal distribution.
Our data meet both conditions increasingly well as the ID grows.
In high dimensions the lengths of most points concentrate around a common value.
As for the orthogonality, the cosine of the angle between two points is a sum of about $\mathrm{ID}$ nearly independent terms of either sign, which largely cancel at high ID, so that it is close to zero. Most pairs of points are therefore nearly orthogonal.
Moreover, in five of our six families no direction has clearly larger variance (Appendix~\ref{sec:appendix_spectrum}), so PCA has nothing special to pick, and its two directions behave like random ones.
Hence the PCA embedding is close to a two-dimensional normal distribution, the Gaussian blob of Figure~\ref{fig:global_shape}a.

\paragraph{Why NE gives a disk at high ID.}
We explain this collapse by the balance of the two forces of the NE methods.
The attractive force pulls neighboring points in the data closer together in the embedding, and the repulsive force acts between all points and keeps them from collapsing onto each other \citep{bohm2022attraction}.
Both forces depend only on the distances between points in the embedding, so the objective does not change when the embedding is rotated, and it prefers no direction by itself.
A direction in the embedding thus has to be created by the input, mainly the neighbor graph and the initialization.
The initialization does not matter: with random instead of the default initialization, the three methods give the same disk, with nearly unchanged measures (Appendix~\ref{sec:appendix_disk}).
This leaves the neighbor graph, which creates a direction in the embedding through points that are far apart on the manifold and are therefore linked only by a long chain of neighbors: the attraction pulls each pair of neighbors in the chain together, but the two ends of a long chain still end up far apart, so the embedding tends to stretch along the chain.
Indeed, in nearly all NE embeddings of all families and IDs, points that are more steps apart in the neighbor graph are on average farther apart in the embedding (Appendix~\ref{sec:appendix_hops}).
At low ID, these chains are long, but at high ID they are short. For example, in the affine subspace a point reaches its $2500$th nearest neighbor through a chain of about $13$ neighbors at $\mathrm{ID} = 2$, but of only $2$ to $3$ at $\mathrm{ID} = 128$.
At high ID the graph thus contains no long chains, and the embedding becomes round and, in our embeddings, uniformly filled: a disk.

\paragraph{What is left at high ID.}
Except for UMAP, the global measure stays clearly above the random value at high ID (Figure~\ref{fig:global}b), so some global information, a property of each point that depends on the whole data set, is still left in these embeddings.
To see what is kept, we color the points in the last column of Figure~\ref{fig:global_shape}a by their mean distance to all other points in the data, from central (small mean distance) to peripheral (large mean distance).
t-SNE and PaCMAP place the central points at the center of the disk and the peripheral points at its edge, so that the radius of a point in the embedding, its distance to the center of the disk, reflects how central the point is in the data.
To measure how much of the Pearson correlation this radius carries, we keep the radius of every point but replace its angle by a random one, so that the new embedding carries only the radius.
For t-SNE and PaCMAP, the radius alone gives a Pearson correlation of $0.13$ out of $0.15$ of the full embedding (Figure~\ref{fig:global_shape}b1).
The sphere is the exception in Figure~\ref{fig:global}a: all its points are equally central, so that the radius carries nothing and the Pearson correlation of t-SNE and PaCMAP falls almost to the random value.
For PCA the radius alone gives only $0.04$ of $0.13$; instead, the full value is close to $\sqrt{2/\mathrm{ID}} = 0.125$ (Figure~\ref{fig:global_shape}b2), which we derive in Appendix~\ref{sec:appendix_pca_sqrt} from the fact that PCA keeps two of $\mathrm{ID}$ equivalent directions.

UMAP keeps neither: its embedding shows no ordering from center to edge, and its Pearson correlation of $0.04$ at $\mathrm{ID} = 128$ is close to the random value.
We trace this to the negative sampling of UMAP, which is known to change the objective that UMAP effectively optimizes \citep{damrich2021umap, damrich2023tsne}.
UMAP draws a fixed number of negative samples per edge of the neighbor graph rather than per point, so points with many edges receive more repulsion.
A likely mechanism is therefore that the central points, which tend to have more edges at high ID \citep{radovanovic2010hubs}, receive extra repulsion that cancels their extra attraction, so that they are no longer pulled towards the center.

To test the cause, we reimplemented the optimization of UMAP, which reproduces the library in its standard form, and drew the same total number of negative samples per point instead of per edge.
The Pearson correlation then rises from $0.04$ to $0.13$, close to that of t-SNE, and the central points move to the center (Figure~\ref{fig:global_shape}b3; all families in Figure~\ref{fig:umap_decoupled}).
This test supports the mechanism and adds to the known effects of negative sampling: allocating the negative samples per edge rather than per point removes the information on how central each point is.

\section{Conclusion and discussion}
\label{sec:discussion}
\label{sec:conclusion}

\paragraph{Conclusion.}
On manifolds whose ID and shape can be controlled separately, all methods lose local and global structure as the ID increases, and what remains depends less on the shape and more on the ID and the method: local structure depends on the ID but hardly on the shape, whereas global structure is set by the manifold at low ID and by the method at high ID.

\paragraph{Implications.}
Differences in quality or appearance between the embeddings of different data sets may reflect differences in ID rather than in shape. For the quality, the local measures depend on the ID but hardly on the shape (Section~\ref{sec:local_shape}), so a data set whose embedding keeps fewer neighbors than that of another may simply have a higher ID, rather than be less suited to the method. For the appearance, manifolds of different shape give different layouts at low ID, but at high ID they all give the same layout, which is set by the method (Section~\ref{sec:shape_limit}); two embeddings of high-ID data that look alike, or that look featureless, therefore say little about the shape of the data, although some methods still keep global information, such as how central each point is for t-SNE and PaCMAP.

\paragraph{Limitations.}
First, our data are idealized: they are free of noise, contain no clusters, have uniform or smoothly varying density and the same ID everywhere.
We have not tested whether these findings hold for real data.
Second, both local measures are computed only at $k = 30$.
Third, we consider only three NE methods and PCA, and not, for example, Isomap or TriMap.
Fourth, we use the default hyperparameters of each method, and the gaps between the methods change with $n$ (Appendix~\ref{sec:appendix_nsweep}).

\begin{ack}
The research leading to these results was funded by the Special Research Fund (BOF) of Ghent University (BOF20/IBF/117), the Flemish Government under the ``Onderzoeksprogramma Artifici\"ele Intelligentie (AI) Vlaanderen'' programme, and the FWO (project no.\ G073924N).
\end{ack}

\bibliography{reference}

\appendix
\raggedbottom

\clearpage
\section{Data and measures}
\label{sec:appendix_setup}
This appendix supplements Section~\ref{sec:setup}.

\subsection{Manifold families}
\label{sec:appendix_manifolds}
\begin{table}[H]
  \centering
  \caption{\textbf{Result.} The variance of five families spreads over about $\mathrm{ID}$ directions and that of nonlinear manifold~I over about $2\,\mathrm{ID}$; at $\mathrm{ID} = 48$ nearly all pairs of points lie within $1.5$ times the distance to the $30$th nearest neighbor, whereas at $\mathrm{ID} = 2$ only $1\,\%$ do. \textbf{Computation.} Each family is generated with the generator of scikit-dimension \citep{bac2021} that produces the corresponding benchmark data sets \citep{hein2005, rozza2012, campadelli2015}, with the ID set by us and the smallest ambient dimension that the generator allows; the data are padded with zero coordinates to at least $100$ dimensions, which leaves all distances unchanged. Effective variance directions: participation ratio $(\sum_l \lambda_l)^2 / \sum_l \lambda_l^2$ of the eigenvalues $\lambda_l$ of the covariance matrix. Within $1.5$ times: fraction of pairs whose distance is at most $1.5$ times the distance to the $30$th nearest neighbor. Both at $n = 5000$. \textbf{Reading.} One row per family. The measured effective number of directions lies within $6\,\%$ of the given expression at every ID; the last column is for $\mathrm{ID} = 48$, and at $\mathrm{ID} = 2$ it is $0.01$ for every family.}
  \label{tab:manifolds}
  \small
  \begin{tabular}{lllcc}
    \toprule
    Name in this paper & Generator & Ambient dimension & \shortstack{Effective variance\\directions} & \shortstack{Within $1.5$ times\\($\mathrm{ID} = 48$)} \\
    \midrule
    Affine subspace & M9 & $\mathrm{ID}$ & $\mathrm{ID}$ & $0.99$ \\
    Gaussian & M12 & $\mathrm{ID}$ & $\mathrm{ID}$ & $0.97$ \\
    Sphere & M1 & $\mathrm{ID} + 1$ & $\mathrm{ID} + 1$ & $1.00$ \\
    Hypercube surface & M10a--d & $\mathrm{ID} + 1$ & $\mathrm{ID} + 1$ & $1.00$ \\
    Nonlinear manifold I & M4, M6, M8 & $2\,\mathrm{ID}$ & $2\,\mathrm{ID}$ & $1.00$ \\
    Nonlinear manifold II & Mn1, Mn2 & $4\,\mathrm{ID}$ & $\mathrm{ID}$ & $0.99$ \\
    \bottomrule
  \end{tabular}
\end{table}

\FloatBarrier

\subsection{Dependence on the number of points}
\label{sec:appendix_nsweep}
\begin{figure}[H]
  \centering
  \includegraphics[width=\textwidth]{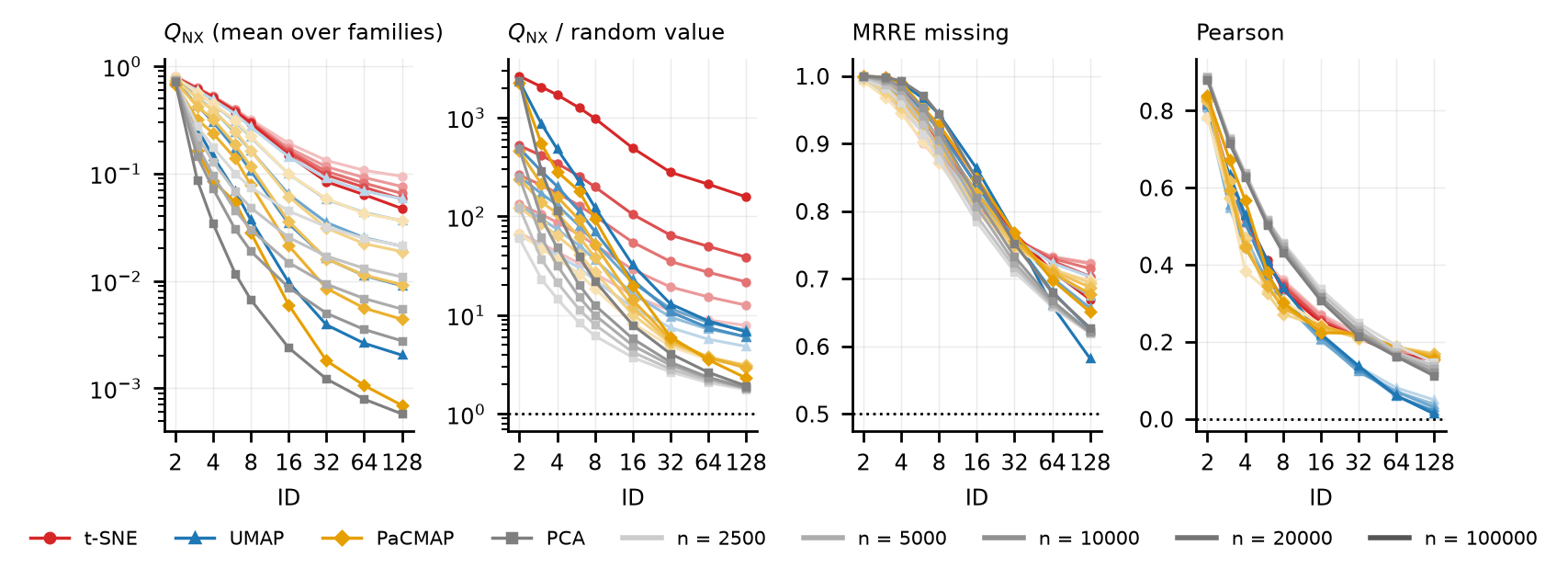}
  \caption{\textbf{Result.} The trends with the ID are the same for every $n$; what changes most is the neighbor overlap of UMAP and PaCMAP, whose fall moves to lower ID as $n$ grows, whereas that of t-SNE hardly moves. \textbf{Computation.} $n \in \{2500, 5000, 10\,000, 20\,000, 100\,000\}$, six families, $\mathrm{ID} \in \{2, 3, 4, 6, 8, 16, 32, 64, 128\}$, every data set generated anew. Methods and settings as in Section~\ref{sec:setup}; the NE methods with three seeds at $\mathrm{ID} = 128$ and one seed at the other IDs. Both local measures on all $n$ points; the Pearson correlation on a fixed random subset of $5000$ points. \textbf{Reading.} Panels from left to right: neighbor overlap (logarithmic axis), neighbor overlap divided by its random value, MRRE missing and Pearson correlation, each averaged over the six families. Color: method; from light to dark: $n$ from $2500$ to $100\,000$. Dotted lines: random embedding.}
  \label{fig:nsweep}
\end{figure}

All results in the main text use $n = 5000$ points; since at high ID the $30$ nearest neighbors of a point are hardly closer to it than the other points (Table~\ref{tab:manifolds}), and how close they are depends on $n$, we repeat the experiment for other $n$ (Figure~\ref{fig:nsweep}, Table~\ref{tab:nsweep}).

\begin{table}[H]
  \centering
  \caption{\textbf{Result.} Between $n = 2500$ and $100\,000$, the quarter ID falls from $11.7$ to $3.6$ for UMAP and from $8.8$ to $3.0$ for PaCMAP, but only from $14.8$ to $11.9$ for t-SNE, so that the ratio grows from $1.5$ to $21.5$; the margin of UMAP over PCA in MRRE missing shrinks from $0.084$ to $0.003$ at $n = 20\,000$ and is negative at $n = 100\,000$; the Pearson correlation of PCA falls from $0.151$ to $0.108$, which Appendix~\ref{sec:appendix_pca_sqrt} explains. \textbf{Computation.} Quarter ID: ID at which the neighbor overlap, averaged over the families, falls to a quarter of its value at $\mathrm{ID} = 2$, interpolated on a logarithmic scale. Ratio: neighbor overlap of t-SNE divided by that of UMAP at $\mathrm{ID} = 32$. UMAP $-$ PCA: difference in MRRE missing at $\mathrm{ID} = 128$. PCA Pearson: affine subspace at $\mathrm{ID} = 128$. \textbf{Reading.} One row per $n$; the quantities are those that change most with $n$.}
  \label{tab:nsweep}
  \begin{tabular}{lccccccc}
    \toprule
     & \multicolumn{4}{c}{Quarter ID} & & & \\
    \cmidrule(lr){2-5}
    $n$ & t-SNE & UMAP & PaCMAP & PCA & Ratio & UMAP $-$ PCA & PCA Pearson \\
    \midrule
    $2500$ & $14.8$ & $11.7$ & $8.8$ & $3.9$ & $1.5$ & $0.084$ & $0.151$ \\
    $5000$ & $13.6$ & $9.0$ & $7.4$ & $3.3$ & $2.0$ & $0.055$ & $0.131$ \\
    $10\,000$ & $13.1$ & $7.2$ & $6.1$ & $3.0$ & $3.0$ & $0.036$ & $0.126$ \\
    $20\,000$ & $12.6$ & $5.7$ & $5.1$ & $2.8$ & $6.0$ & $0.003$ & $0.123$ \\
    $100\,000$ & $11.9$ & $3.6$ & $3.0$ & $2.6$ & $21.5$ & $-0.045$ & $0.108$ \\
    \bottomrule
  \end{tabular}
\end{table}

\paragraph{Further dependences on $n$.}
In MRRE missing, t-SNE and UMAP differ by at most $0.005$ at $\mathrm{ID} = 32$ for every $n$.
For $n = 100\,000$, UMAP is below PCA in MRRE missing at $\mathrm{ID} = 64$ and $128$ on every family.
t-SNE and PaCMAP stay above PCA at high ID for every $n$, and at $\mathrm{ID} \le 6$ PCA is equal to or slightly above all three NE methods for every $n$.

At $\mathrm{ID} = 2$ the NE methods do not exceed PCA in the neighbor overlap: on three of the six families, PCA is equal to or above all three NE methods for every $n$.
From $\mathrm{ID} = 3$ on, all three NE methods are above PCA on every family for every $n$.

The ID beyond which PCA is overtaken by t-SNE and PaCMAP in the Pearson correlation decreases as $n$ grows: it lies between $64$ and $128$ for $n = 2500$, between $32$ and $64$ for $n = 5000$ to $20\,000$, and for $n = 100\,000$ between $16$ and $32$ for PaCMAP and between $32$ and $64$ for t-SNE.

\begin{figure}[H]
  \centering
  \includegraphics[width=\textwidth]{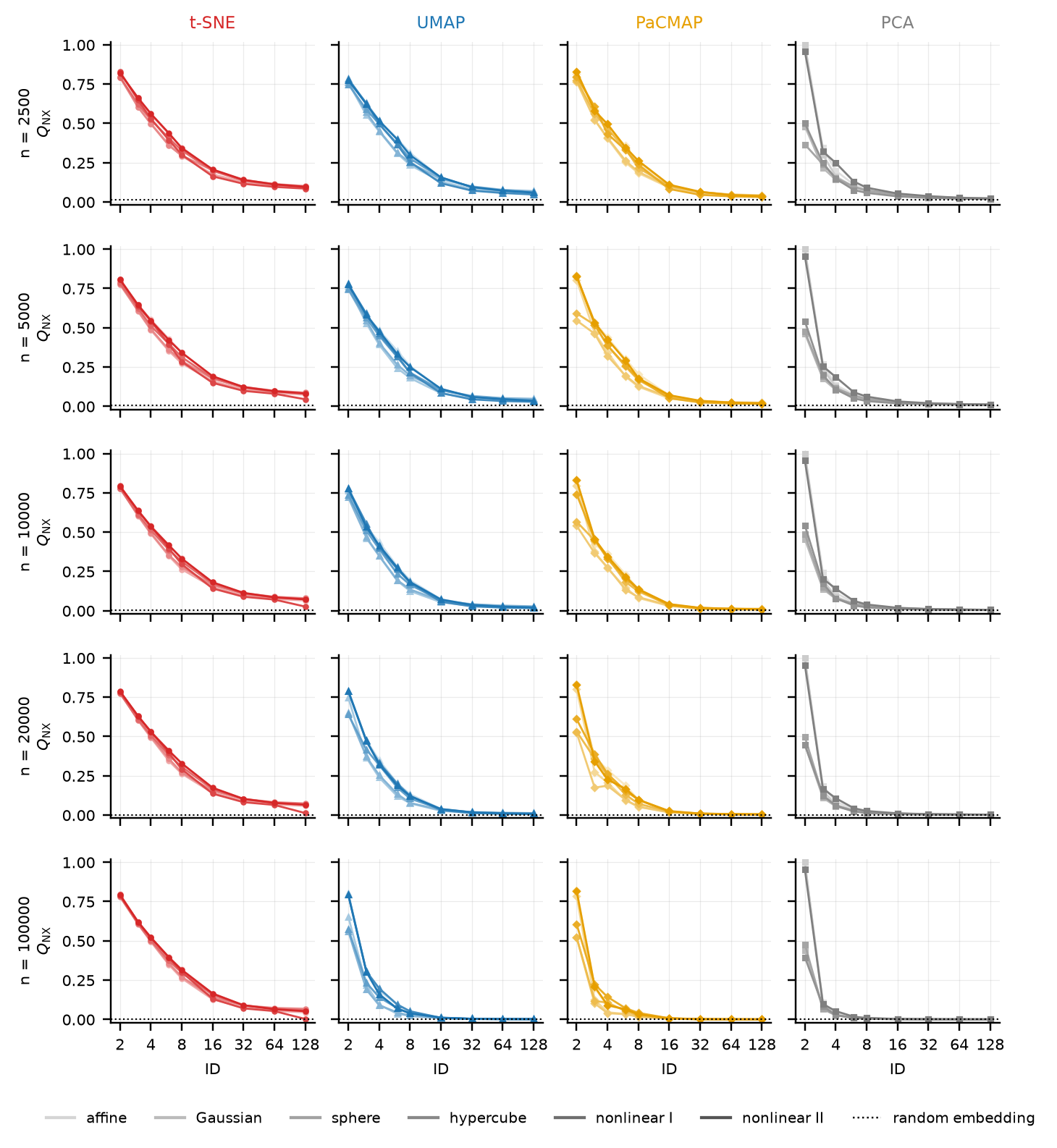}
  \caption{\textbf{Result.} For every $n$, the neighbor overlap of the six families nearly coincides for each method, apart from PaCMAP and PCA at $\mathrm{ID} = 2$, as for $n = 5000$ in Figure~\ref{fig:local}a(1); at $\mathrm{ID} = 8$, the neighbor overlap of t-SNE differs between the families by $0.055$ to $0.070$ across the five values of $n$. As $n$ grows, the curves of UMAP and PaCMAP fall at lower ID, whereas those of t-SNE hardly change. \textbf{Computation.} Settings as in Figure~\ref{fig:nsweep}. \textbf{Reading.} Rows: $n$ from $2500$ to $100\,000$; columns: methods; shade: family, from affine subspace (lightest) to nonlinear manifold~II (darkest). Dotted line: random embedding.}
  \label{fig:nsweep_qnx}
\end{figure}

\begin{figure}[H]
  \centering
  \includegraphics[width=\textwidth]{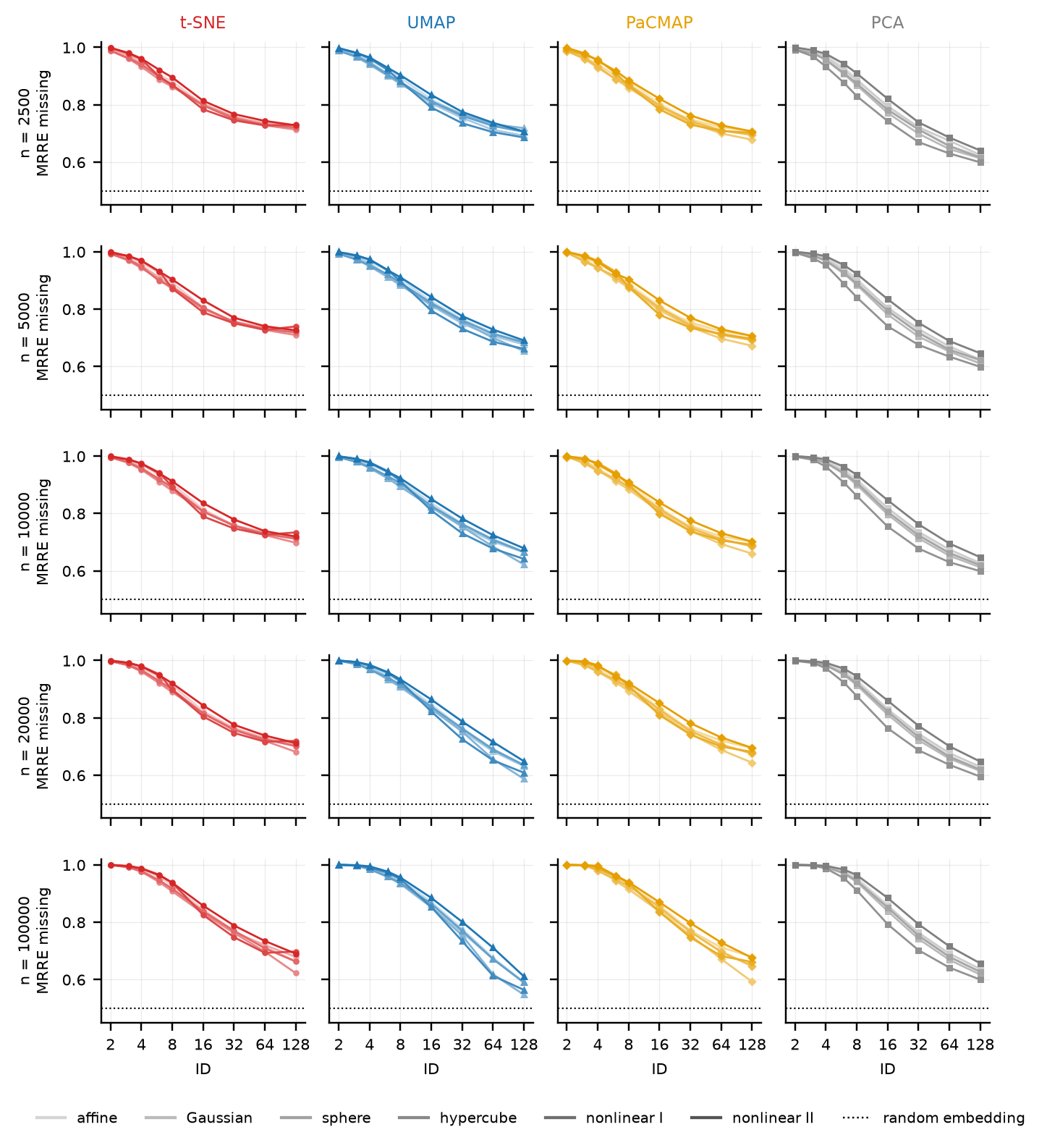}
  \caption{\textbf{Result.} For every $n$, MRRE missing of the six families nearly coincides for each method, as for $n = 5000$ in Figure~\ref{fig:local}a(2). At high ID the curves of UMAP fall further as $n$ grows, and for $n = 100\,000$ they lie below those of PCA at $\mathrm{ID} = 64$ and $128$ on every family. \textbf{Computation.} Settings as in Figure~\ref{fig:nsweep}. \textbf{Reading.} Rows: $n$ from $2500$ to $100\,000$; columns: methods; shade: family, from affine subspace (lightest) to nonlinear manifold~II (darkest). Dotted line: random embedding.}
  \label{fig:nsweep_mrre}
\end{figure}

\begin{figure}[H]
  \centering
  \includegraphics[width=\textwidth]{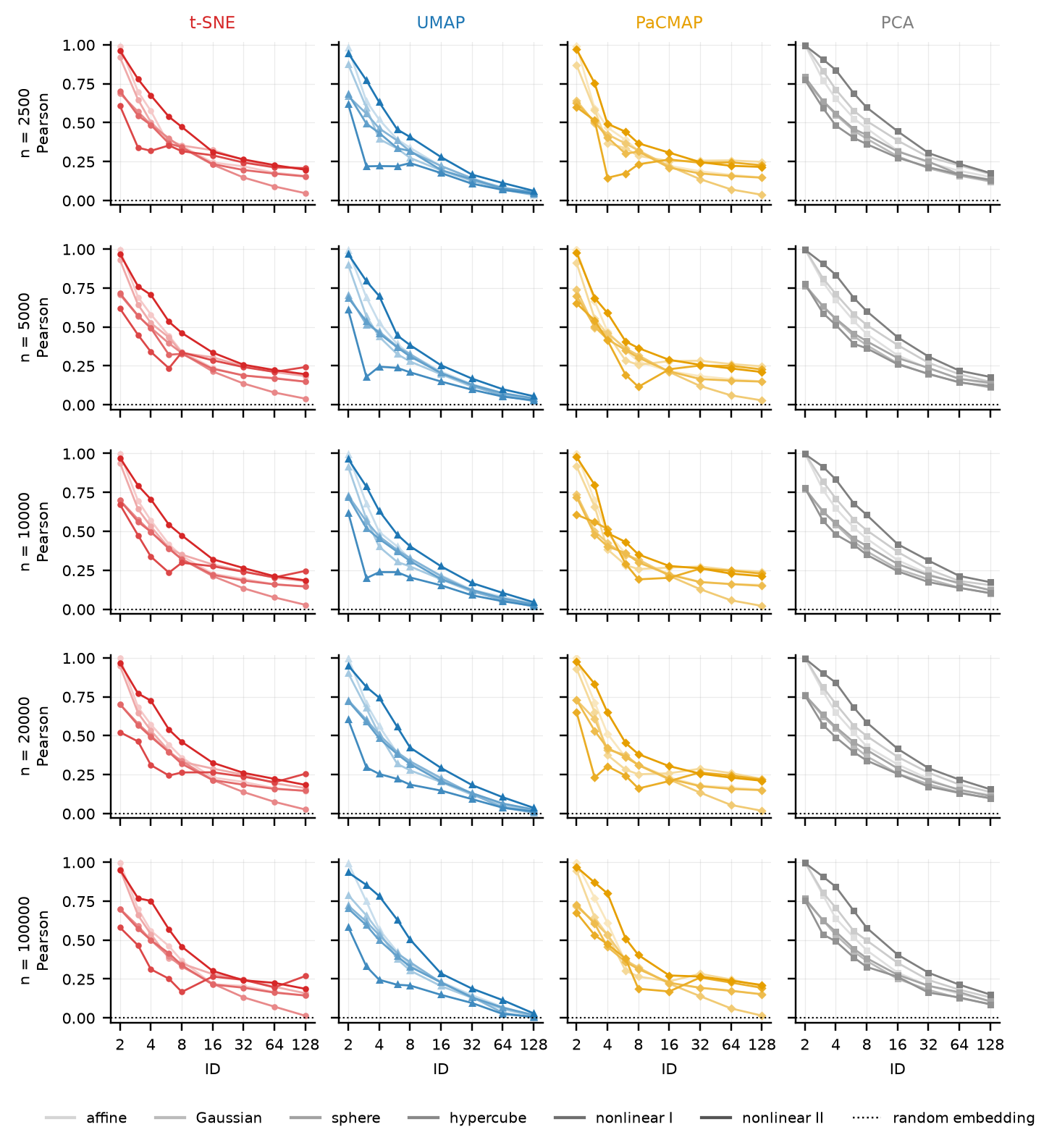}
  \caption{\textbf{Result.} For every $n$, the Pearson correlation differs more between the families at low ID than at high ID, as for $n = 5000$ in Figure~\ref{fig:global}a; for t-SNE, its range over the families is $0.33$ to $0.48$ at $\mathrm{ID} = 2$ and $0.16$ to $0.26$ at $\mathrm{ID} = 128$. On the sphere, the Pearson correlation of t-SNE and PaCMAP falls almost to the random value at high ID for every $n$. \textbf{Computation.} Settings as in Figure~\ref{fig:nsweep}; the Pearson correlation is computed on a fixed random subset of $5000$ points. \textbf{Reading.} Rows: $n$ from $2500$ to $100\,000$; columns: methods; shade: family, from affine subspace (lightest) to nonlinear manifold~II (darkest). Dotted line: random embedding.}
  \label{fig:nsweep_pearson}
\end{figure}

\begin{figure}[H]
  \centering
  \includegraphics[width=0.8\textwidth]{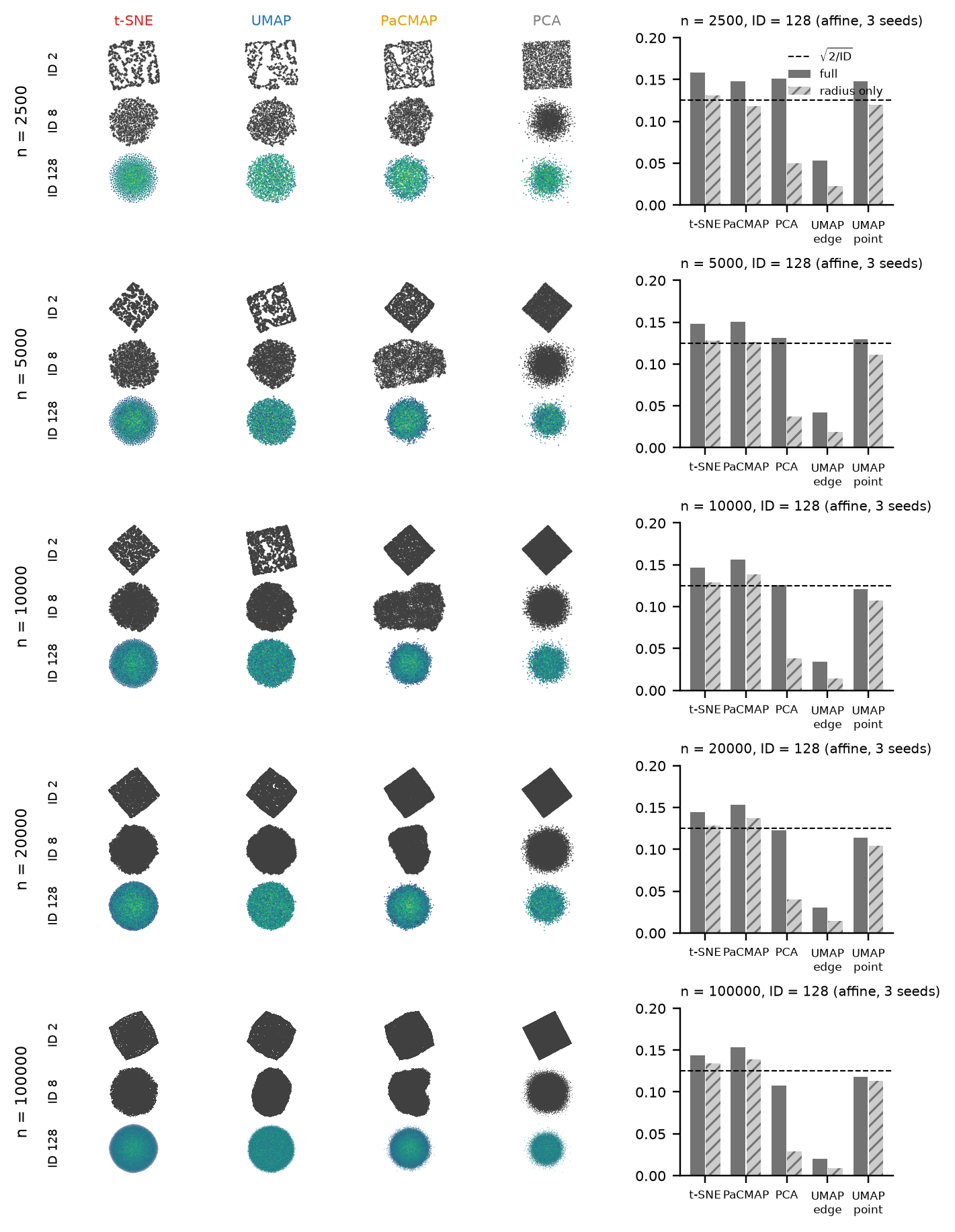}
  \caption{\textbf{Result.} For every $n$, the embeddings of the affine subspace collapse at $\mathrm{ID} = 128$ onto a disk for the NE methods and a Gaussian blob for PCA, as in Figure~\ref{fig:global_shape}, and the remaining global information is the same: t-SNE and PaCMAP keep a Pearson correlation of $0.14$ to $0.16$, of which the radius alone gives $0.12$ to $0.14$, whereas for PCA the radius alone gives $0.03$ to $0.05$; UMAP keeps little with negative samples per edge and $0.11$ to $0.15$ with negative samples per point. On the sphere, the radius alone gives at most $0.005$ for t-SNE and PaCMAP. \textbf{Computation.} Affine subspace. Left: embeddings at $\mathrm{ID} = 2$, $8$ and $128$ (seed 0); at $\mathrm{ID} = 128$ the points are colored by their mean distance to all other points in the data, as in Figure~\ref{fig:global_shape}a. Right: Pearson correlation at $\mathrm{ID} = 128$ of the full embedding and of the radius-only embedding of Section~\ref{sec:shape_limit}, mean over three seeds, computed on a fixed random subset of $5000$ points. \textbf{Reading.} One row per $n$. Bars: full embedding (dark) and radius only (hatched); dashed line: $\sqrt{2/\mathrm{ID}}$; UMAP edge and UMAP point: negative samples drawn per edge, as in UMAP, and per point.}
  \label{fig:nsweep_shape}
\end{figure}

\paragraph{What does not depend on $n$.}
From $\mathrm{ID} = 3$ on, the methods rank in the neighbor overlap as t-SNE, UMAP, PaCMAP, PCA for every $n$; the dependence of each measure on the family is shown for every $n$ in Figures~\ref{fig:nsweep_qnx} to~\ref{fig:nsweep_shape}.

\FloatBarrier

\clearpage
\subsection{Selection of the quality measures}
\label{sec:appendix_selection}
We select the measures on the $30$ data sets of Table~\ref{tab:selection_data}, which are independent of the manifolds studied in this paper.
Each data set is embedded in two dimensions with t-SNE, UMAP, PaCMAP, Isomap, PCA and random projection (default parameters), and all $26$ label-free measures of \citet{bae2025metric} are computed with ZADU \citep{zadu}.

\begin{table}[H]
  \centering
  \caption{\textbf{Computation.} Eleven synthetic data sets of known ID: nine obtained by mapping a uniform sample of $[0,1]^k$, $k \in \{2, 3, 4, 6, 8, 12, 16, 24, 32\}$, smoothly into $\mathbb{R}^{100}$, and two composed of pieces of different ID; and $19$ real data sets. $n$: number of points (at most $5000$, after subsampling and removal of duplicates); $p$: number of features after preprocessing (pixels: min--max scaling to $[0, 1]$; encoder features: $\ell_2$ normalization; single-cell RNA: normalization, $\log(1+x)$ and $2000$ highly variable genes; tabular: per-feature standardization). \textbf{Reading.} One row per data set, grouped into synthetic and real data; the column Type gives the kind of real data.}
  \label{tab:selection_data}
  \small
  \begin{tabular}{llrr}
    \toprule
    Data set & Type & $n$ & $p$ \\
    \midrule
    Smooth maps of $[0,1]^k$, $k \in \{2, 3, 4, 6, 8, 12, 16, 24, 32\}$ ($9$ data sets) & synthetic & $5000$ & $100$ \\
    Pieces of ID $2$, $5$, $10$, $20$ & synthetic & $5000$ & $100$ \\
    Pieces of ID $1$, $4$, $8$, $16$ & synthetic & $5000$ & $100$ \\
    \midrule
    MNIST & pixels & $5000$ & $784$ \\
    Fashion-MNIST & pixels & $5000$ & $784$ \\
    KMNIST & pixels & $5000$ & $784$ \\
    USPS & pixels & $5000$ & $256$ \\
    SVHN & pixels & $5000$ & $3072$ \\
    CIFAR-10 & pixels & $5000$ & $3072$ \\
    COIL-100 & pixels & $5000$ & $1024$ \\
    CIFAR-10 (CLIP) & encoder features & $5000$ & $768$ \\
    CIFAR-10 (DINO) & encoder features & $5000$ & $768$ \\
    CIFAR-100 (CLIP) & encoder features & $5000$ & $768$ \\
    20 Newsgroups (MPNet) & encoder features & $4839$ & $768$ \\
    AG News (MPNet) & encoder features & $5000$ & $768$ \\
    Pancreas & single-cell RNA & $3696$ & $2000$ \\
    PBMC 10k & single-cell RNA & $5000$ & $2000$ \\
    Letter & tabular & $4883$ & $16$ \\
    Optdigits & tabular & $5000$ & $62$ \\
    Covertype & tabular & $4950$ & $86$ \\
    MiniBooNE & tabular & $4984$ & $50$ \\
    ISOLET & tabular & $5000$ & $617$ \\
    \bottomrule
  \end{tabular}
\end{table}

\paragraph{Grouping.}
Within each data set, every measure ranks the six methods (after orienting all measures so that higher is better); two measures are compared by the Spearman correlation of these rankings over all data sets.
Average-linkage clustering of the correlations, cut at a correlation of $0.8$, yields groups of measures that rank the methods nearly identically: one group each for false neighbors (trustworthiness, MRRE false, LCMC, T\&C and others), missed neighbors (continuity, MRRE missing), global distances (Pearson and Spearman correlations of pairwise distances) and cluster structure (cohesiveness); two groups for density (KL divergence and distance to measure, one for each bandwidth); and three groups that contain stress or Procrustes alone.

\paragraph{Choice.}
We keep one measure from each of the groups of false neighbors, missed neighbors and global distances.
From the first group we take the LCMC, which equals the neighbor overlap minus the constant $k/(n-1)$; all members of this group are correlated with each other at about $0.95$.
From the second group we take MRRE missing, the member with the highest mean correlation to the rest of its group; the measure set of \citet{bae2025metric} contains it with $k = 10$ and $k = 100$, and we use $k = 30$ so that both local measures have the same neighborhood size.
From the third group we take the Pearson correlation of pairwise distances.
We do not use the groups of cluster structure and density, since our manifolds have no clusters and uniform or smoothly varying density, nor stress and Procrustes, which, as implemented in ZADU, do not rescale the embedding, so that for the NE methods, whose scale is arbitrary, their values are dominated by this scale.

\FloatBarrier

\subsection{Stability of the nearest neighbors in the data}
\label{sec:appendix_knn_stab}
Since distances concentrate at high ID, we check whether the $30$ nearest neighbors, the target of both local measures, are still well defined there; if a slight change of the data replaced them, a low neighbor overlap would partly reflect an unstable target rather than a loss in the embedding (Table~\ref{tab:knn_stab}).

\begin{table}[H]
  \centering
  \caption{\textbf{Result.} The overlap decreases with the ID, so the nearest neighbors do become less stable at high ID, but the decrease is small compared with the loss in the embeddings: at $\mathrm{ID} = 128$ and $\alpha = 0.05$ the overlap is still $0.88$ to $0.94$, whereas the neighbor overlap of the embeddings is below $0.1$ for every method (Figure~\ref{fig:local}b(1)); this holds for $\alpha$ up to $0.2$. \textbf{Computation.} Every point is moved by a random vector in a uniformly random direction, whose length is $\alpha$ times the median distance of the points to their $30$th nearest neighbor; we compute the overlap of the $30$ nearest neighbors before and after. \textbf{Reading.} Rows: $\alpha$; columns: ID; entries: range over the six families. The value of $\alpha$ is our choice.}
  \label{tab:knn_stab}
  \begin{tabular}{lcccc}
    \toprule
    $\alpha$ & $\mathrm{ID} = 2$ & $8$ & $32$ & $128$ \\
    \midrule
    $0.05$ & $0.96$--$0.98$ & $0.93$--$0.96$ & $0.90$--$0.95$ & $0.88$--$0.94$ \\
    $0.1$ & $0.92$--$0.96$ & $0.86$--$0.93$ & $0.80$--$0.90$ & $0.77$--$0.89$ \\
    $0.2$ & $0.84$--$0.92$ & $0.72$--$0.87$ & $0.63$--$0.81$ & $0.57$--$0.78$ \\
    \bottomrule
  \end{tabular}
\end{table}
\FloatBarrier

\subsection{Values of the measures for a random embedding}
\label{sec:appendix_baselines}
We derive the values of the three measures for a random embedding, in which the points $y_1, \dots, y_n$ are drawn independently from the same continuous distribution in the plane, independently of the data; the main text uses the standard normal distribution, but the results hold for any continuous distribution.
All three derivations rest on one fact: since the $y_j$ are exchangeable and independent of the data, the ranks $\rho^Y_{ij}$ of the other $n - 1$ points among the neighbors of point $i$ in the embedding form a uniformly random permutation of $\{1, \dots, n-1\}$, independent of the data (ties have probability $0$).

\paragraph{Neighbor overlap.}
For each point $i$, the set $N_k^Y(i)$ is a uniformly random subset of $k$ of the other $n - 1$ points, so each of the $k$ points in $N_k^X(i)$ belongs to it with probability $k/(n-1)$.
Hence $\mathbb{E}\lvert N_k^X(i) \cap N_k^Y(i) \rvert = k^2/(n-1)$ and
\begin{equation}
  \mathbb{E}\, Q_{\mathrm{NX}}(k) = \frac{k}{n-1},
\end{equation}
which is $0.0060$ for $n = 5000$ and $k = 30$.

\paragraph{MRRE missing.}
The $k$ nearest neighbors of point $i$ in the data have the ranks $\rho^X_{ij} = l$ for $l = 1, \dots, k$, and the rank $\rho^Y_{ij}$ of each of them in the embedding is uniform on $\{1, \dots, n-1\}$.
Hence
\begin{equation}
  \mathbb{E}\,\lvert \rho^Y_{ij} - l \rvert = \frac{1}{n-1} \sum_{u=1}^{n-1} \lvert u - l \rvert = \frac{l(l-1) + (n-l)(n-l-1)}{2(n-1)} = \frac{n - 2l + 1}{2} - \frac{1}{2} + \frac{l(l-1)}{n-1}.
\end{equation}
For $k \le (n+1)/2$, all terms of $C_k$ are positive and $C_k = (n+1) H_k - 2k$, where $H_k = \sum_{l=1}^{k} 1/l$.
Inserting the expected deviation into the definition of $M_k$ gives
\begin{equation}
  \mathbb{E}\, M_k = 1 - \frac{1}{C_k} \sum_{l=1}^{k} \frac{\mathbb{E}\,\lvert \rho^Y_{ij} - l \rvert}{l} = \frac{1}{2} + \frac{H_k - k(k-1)/(n-1)}{2\,C_k}.
\end{equation}
Since $C_k \approx n H_k$, the second term is about $1/(2n)$; for $n = 5000$ and $k = 30$, $\mathbb{E}\, M_k = 0.5001$.

\paragraph{Pearson correlation.}
Conditional on the data, write $P = \sum_{i<j} a_{ij} u_{ij}$ with the fixed weights $a_{ij} = (d^X_{ij} - \bar d^X) / (\sum_{i<j} (d^X_{ij} - \bar d^X)^2)^{1/2}$ and the random terms $u_{ij} = (d^Y_{ij} - \bar d^Y) / (\sum_{i<j} (d^Y_{ij} - \bar d^Y)^2)^{1/2}$.
Relabeling the embedding points by a permutation $\pi$ leaves the distribution of the embedding unchanged and maps the pair $(i, j)$ to $(\pi(i), \pi(j))$; since every pair can be mapped to every other pair in this way, $\mathbb{E}\, u_{ij}$ is the same for all pairs.
As $\sum_{i<j} u_{ij} = 0$, every $\mathbb{E}\, u_{ij}$ is $0$, and therefore
\begin{equation}
  \mathbb{E}\,[P \mid \text{data}] = 0
\end{equation}
for every data set and every $n$.

\clearpage
\section{Local structure}
\label{sec:appendix_local}
This appendix supplements Section~\ref{sec:local}.

\subsection{Local flatness of the manifolds}
\label{sec:appendix_flat}
\begin{table}[H]
  \centering
  \caption{\textbf{Result.} The neighborhoods are flat or nearly flat on five families; nonlinear manifold~I is the most curved, with a mean share of $0.88$ to $0.90$ at $\mathrm{ID} = 6$ to $12$. On the hypercube surface the share drops to about $0.91$ for the $5\,\%$ of points with the lowest share at $\mathrm{ID} = 2$, which lie near the edges. \textbf{Computation.} For $1000$ random points, PCA on each point together with its $30$ nearest neighbors; share of the variance in the first $\mathrm{ID}$ directions, averaged over the points. \textbf{Reading.} A share of $1$ means that the neighborhood lies in a flat $\mathrm{ID}$-dimensional patch. Only $\mathrm{ID} < 30$ is shown, where $30$ neighbors can span more than $\mathrm{ID}$ directions.}
  \label{tab:local_flat}
  \begin{tabular}{lccccccc}
    \toprule
    ID & $2$ & $4$ & $6$ & $8$ & $12$ & $16$ & $24$ \\
    \midrule
    Affine subspace & $1.00$ & $1.00$ & $1.00$ & $1.00$ & $1.00$ & $1.00$ & $1.00$ \\
    Gaussian & $1.00$ & $1.00$ & $1.00$ & $1.00$ & $1.00$ & $1.00$ & $1.00$ \\
    Sphere & $1.00$ & $0.99$ & $0.99$ & $0.99$ & $0.99$ & $0.99$ & $1.00$ \\
    Hypercube surface & $0.98$ & $0.96$ & $0.97$ & $0.98$ & $0.99$ & $0.99$ & $1.00$ \\
    Nonlinear manifold~I & $1.00$ & $0.95$ & $0.89$ & $0.88$ & $0.90$ & $0.92$ & $0.98$ \\
    Nonlinear manifold~II & $1.00$ & $1.00$ & $0.99$ & $0.99$ & $0.99$ & $0.99$ & $1.00$ \\
    \bottomrule
  \end{tabular}
\end{table}
\FloatBarrier

\subsection{Patch experiment}
\label{sec:appendix_patch}
\begin{table}[H]
  \centering
  \caption{\textbf{Result.} Removing the rest of the manifold raises the neighbor overlap of every method by a similar amount on all families (for t-SNE by $0.03$ to $0.06$ at every ID) and leaves the spread essentially unchanged, except at $\mathrm{ID} = 2$ for PaCMAP and PCA, where it drops (from $0.11$ to $0.02$ and from $0.40$ to $0.19$) because the patches contain no points from the other side of a closed or winding manifold. \textbf{Computation.} For each family and each ID, $10$ random center points; the $1000$ nearest neighbors in the data of each center form a patch. Each method is run on the patch alone (NE methods with three seeds), and the neighbor overlap ($k = 30$) is computed on the points of the patch, both in the patch embedding and in the embedding of the full data set restricted to these points; averaged over centers and seeds. \textbf{Reading.} Spread: maximum minus minimum of the neighbor overlap over the six families. For each method, row ``full'': embedding of the full data set; row ``patch'': embedding of the patch alone.}
  \label{tab:patch}
  \small
  \begin{tabular}{llcccccccc}
    \toprule
    & ID & $2$ & $3$ & $4$ & $6$ & $8$ & $16$ & $32$ & $128$ \\
    \midrule
    t-SNE & full & $0.03$ & $0.04$ & $0.06$ & $0.07$ & $0.04$ & $0.03$ & $0.02$ & $0.02$ \\
     & patch & $0.02$ & $0.03$ & $0.06$ & $0.06$ & $0.05$ & $0.04$ & $0.03$ & $0.01$ \\
    UMAP & full & $0.05$ & $0.05$ & $0.06$ & $0.08$ & $0.06$ & $0.02$ & $0.02$ & $0.01$ \\
     & patch & $0.02$ & $0.02$ & $0.05$ & $0.05$ & $0.06$ & $0.04$ & $0.04$ & $0.02$ \\
    PaCMAP & full & $0.11$ & $0.06$ & $0.04$ & $0.09$ & $0.07$ & $0.03$ & $0.02$ & $0.01$ \\
     & patch & $0.02$ & $0.03$ & $0.05$ & $0.06$ & $0.06$ & $0.03$ & $0.03$ & $0.02$ \\
    PCA & full & $0.40$ & $0.06$ & $0.07$ & $0.03$ & $0.05$ & $0.02$ & $0.01$ & $0.01$ \\
     & patch & $0.19$ & $0.05$ & $0.06$ & $0.03$ & $0.02$ & $0.02$ & $0.01$ & $0.01$ \\
    \bottomrule
  \end{tabular}
\end{table}
\FloatBarrier

\subsection{Ranks of the true neighbors}
\label{sec:appendix_pca_mrre}
\begin{table}[H]
  \centering
  \caption{\textbf{Result.} At $\mathrm{ID} = 2$, PCA keeps more than $99\,\%$ of the true neighbors within rank $500$ on every family, whereas t-SNE, which tears the sphere and the hypercube surface, moves up to $5\,\%$ beyond it. This advantage of PCA holds only at low ID: from $\mathrm{ID} = 8$ on, PCA moves the largest fraction of the true neighbors far back. \textbf{Computation.} For each point, the rank in the embedding of each of its $30$ nearest neighbors in the data (seed 0 for the NE methods). \textbf{Reading.} Fraction (\%) of the true neighbors beyond rank $500$; range over the six families.}
  \label{tab:ranks}
  \begin{tabular}{lccccc}
    \toprule
    ID & $2$ & $3$ & $8$ & $32$ & $128$ \\
    \midrule
    t-SNE & $0$--$5$ & $8$--$17$ & $40$--$48$ & $69$--$74$ & $77$--$79$ \\
    UMAP & $0$--$4$ & $5$--$10$ & $29$--$39$ & $66$--$73$ & $77$--$81$ \\
    PaCMAP & $0$--$2$ & $4$--$10$ & $28$--$36$ & $67$--$75$ & $78$--$81$ \\
    PCA & $0$--$1$ & $0$--$10$ & $40$--$63$ & $74$--$80$ & $83$--$85$ \\
    \bottomrule
  \end{tabular}
\end{table}
\FloatBarrier

\subsection{Spectrum of the covariance}
\label{sec:appendix_spectrum}
\begin{table}[H]
  \centering
  \caption{\textbf{Result.} For five families the largest eigenvalue is close to the mean at low ID and rises at high ID to about the upper edge $(1 + \sqrt{\mathrm{ID}/n})^2$ of the eigenvalues of an isotropic sample \citep{marchenko1967distribution}; their spectrum is thus flat up to the sampling noise, and the two directions of PCA are set by this noise. Nonlinear manifold~II is the exception, with a largest eigenvalue of $2.4$ to $2.9$ times the mean at every ID. From $\mathrm{ID} = 8$ on, the two largest eigenvalues of nonlinear manifold~I carry about half the share of the variance that they carry on the other families, since its variance spreads over about $2\,\mathrm{ID}$ directions (Table~\ref{tab:manifolds}). \textbf{Computation.} Eigenvalues of the covariance matrix of each data set: largest eigenvalue divided by the mean of the nonzero eigenvalues, and share of the variance in the two largest eigenvalues. \textbf{Reading.} ``Five families'': all except nonlinear manifold~II; ``others'': all except nonlinear manifold~I; ranges over the families. The row $(1 + \sqrt{\mathrm{ID}/n})^2$ gives the upper edge for comparison.}
  \label{tab:spectrum}
  \small
  \begin{tabular}{lcccc}
    \toprule
    ID & $2$ & $8$ & $32$ & $128$ \\
    \midrule
    $\lambda_1 / \bar\lambda$, five families & $1.01$--$1.16$ & $1.05$--$1.12$ & $1.14$--$1.24$ & $1.32$--$1.50$ \\
    $\lambda_1 / \bar\lambda$, nonlinear manifold~II & $2.36$ & $2.50$ & $2.61$ & $2.94$ \\
    $(1 + \sqrt{\mathrm{ID}/n})^2$ & $1.04$ & $1.08$ & $1.17$ & $1.35$ \\
    \midrule
    Share of the two largest, others & $0.67$--$1.00$ & $0.23$--$0.31$ & $0.069$--$0.082$ & $0.020$--$0.023$ \\
    Share of the two largest, nonlinear manifold~I & $0.55$ & $0.14$ & $0.038$ & $0.012$ \\
    \bottomrule
  \end{tabular}
\end{table}
\FloatBarrier

\clearpage
\section{Global structure}
\label{sec:appendix_global}
This appendix supplements Section~\ref{sec:global}.

\subsection{Pearson correlation within distance bands}
\label{sec:appendix_band}
\begin{figure}[H]
  \centering
  \includegraphics[width=0.6\textwidth]{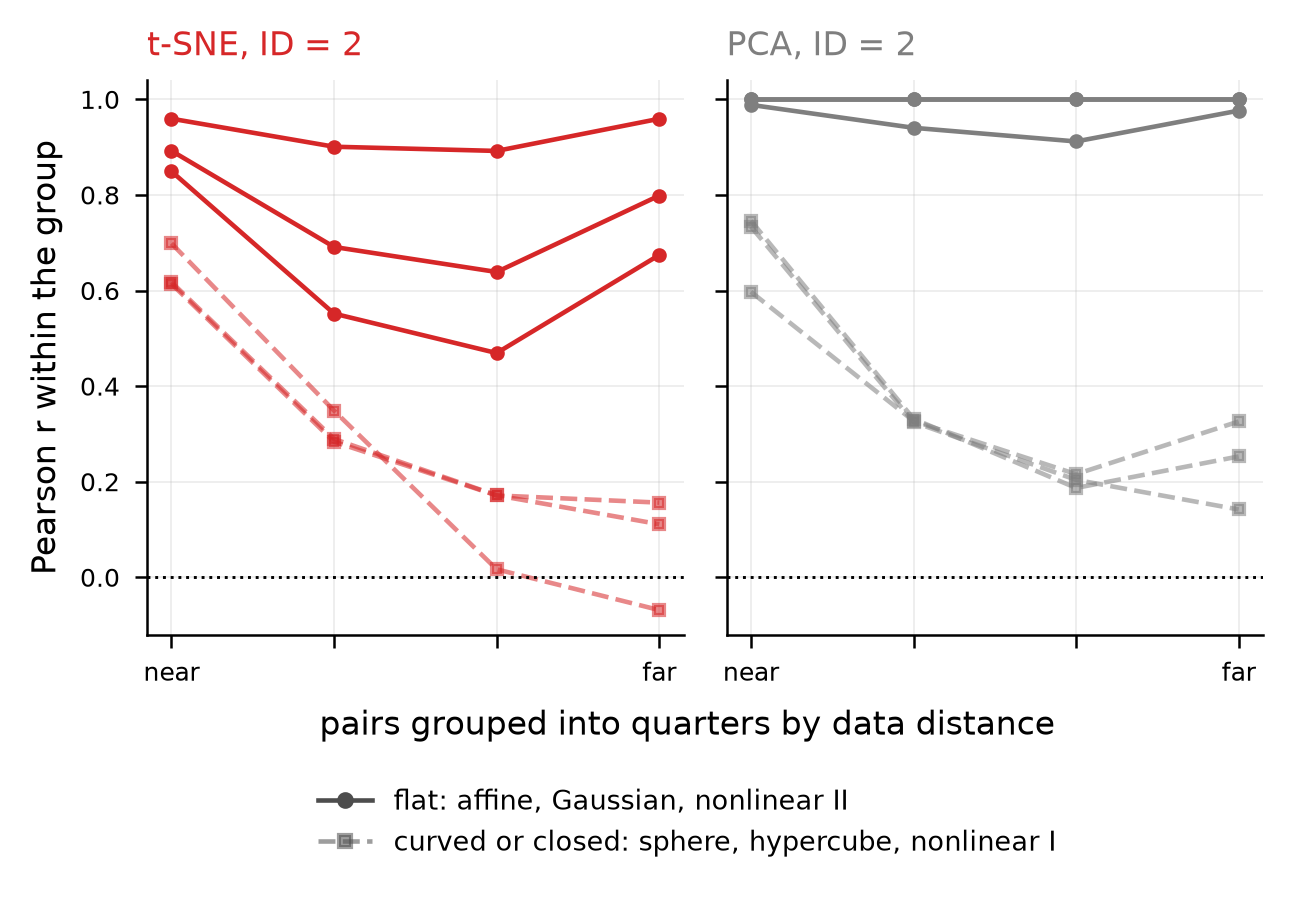}
  \caption{\textbf{Result.} On the flat families the correlation is high in all quarters; on the sphere, the hypercube surface and nonlinear manifold~I it drops in the farthest quarters, where the closed or winding shape forces distant points together or apart. For t-SNE, it is $0.62$ and $0.11$ in the nearest and farthest quarter on the sphere, but $0.96$ in both on the affine subspace. \textbf{Computation.} The pairs that are not among the $30$ nearest neighbors of each other are divided into four quarters by their distance in the data; Pearson correlation of pairwise distances within each quarter, at $\mathrm{ID} = 2$. \textbf{Reading.} Left: t-SNE; right: PCA. Horizontal axis: quarters from the nearest to the farthest pairs. Solid: affine subspace, Gaussian, nonlinear manifold~II; dashed: sphere, hypercube surface, nonlinear manifold~I.}
  \label{fig:band_pearson}
\end{figure}
\FloatBarrier
\clearpage
\subsection{Layouts and remaining global information for the other families}
\label{sec:appendix_shape}

\begin{figure}[H]
  \centering
  \includegraphics[width=\textwidth]{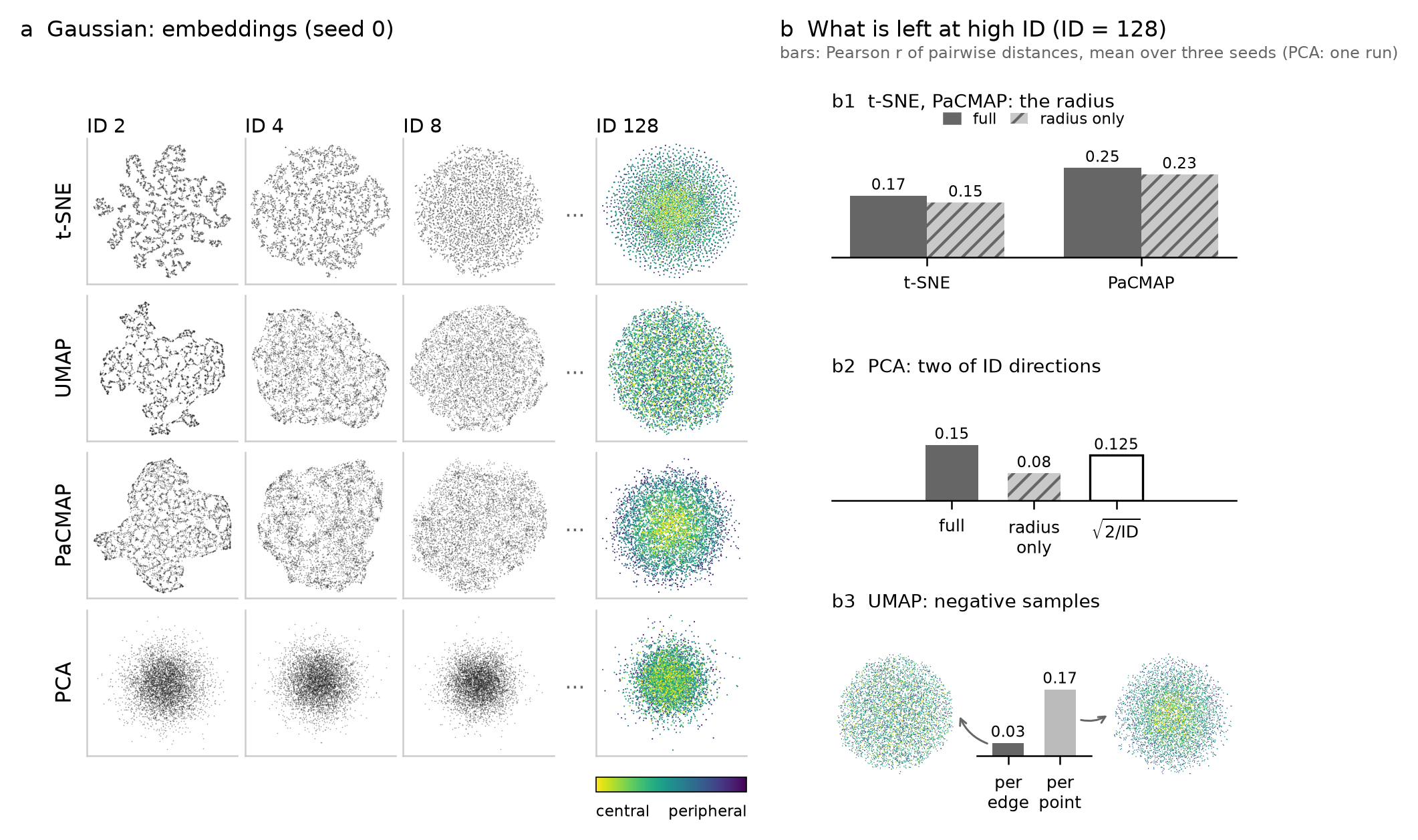}
  \caption{\textbf{Result.} As on the affine subspace, the embeddings collapse onto a disk for the NE methods and a Gaussian blob for PCA, and t-SNE and PaCMAP keep mainly the radius. \textbf{Computation.} As Figure~\ref{fig:global_shape}, for the Gaussian; in panel~b the values are those of the family itself, averaged over three seeds. \textbf{Reading.} As Figure~\ref{fig:global_shape}.}
  \label{fig:shape_gauss}
\end{figure}

\begin{figure}[H]
  \centering
  \includegraphics[width=\textwidth]{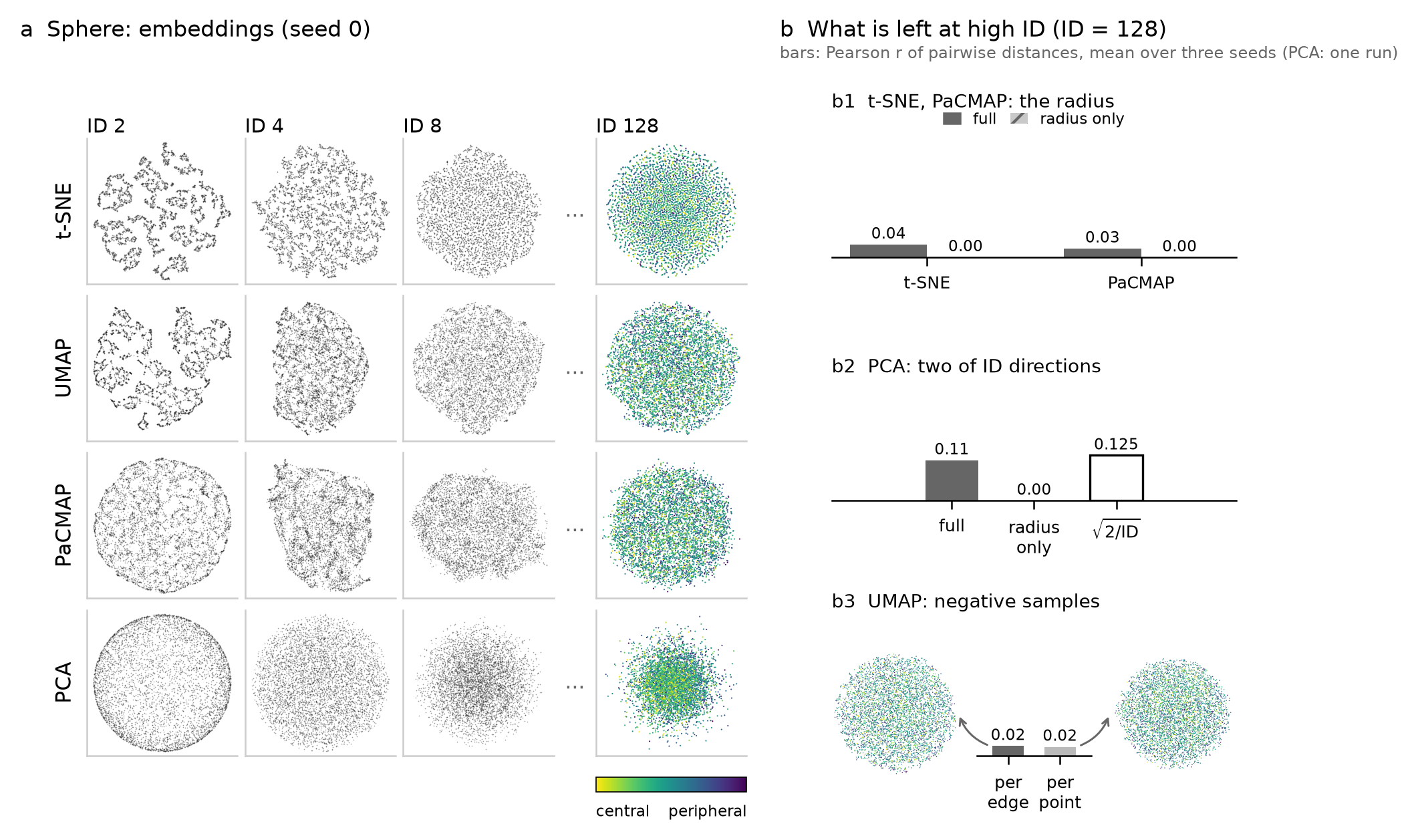}
  \caption{\textbf{Result.} The embeddings converge to the same layouts as on the other families, but all points of the sphere are equally central, so that the radius carries nothing. \textbf{Computation.} As Figure~\ref{fig:shape_gauss}, for the sphere. \textbf{Reading.} As Figure~\ref{fig:global_shape}.}
  \label{fig:shape_sphere}
\end{figure}

\begin{figure}[H]
  \centering
  \includegraphics[width=\textwidth]{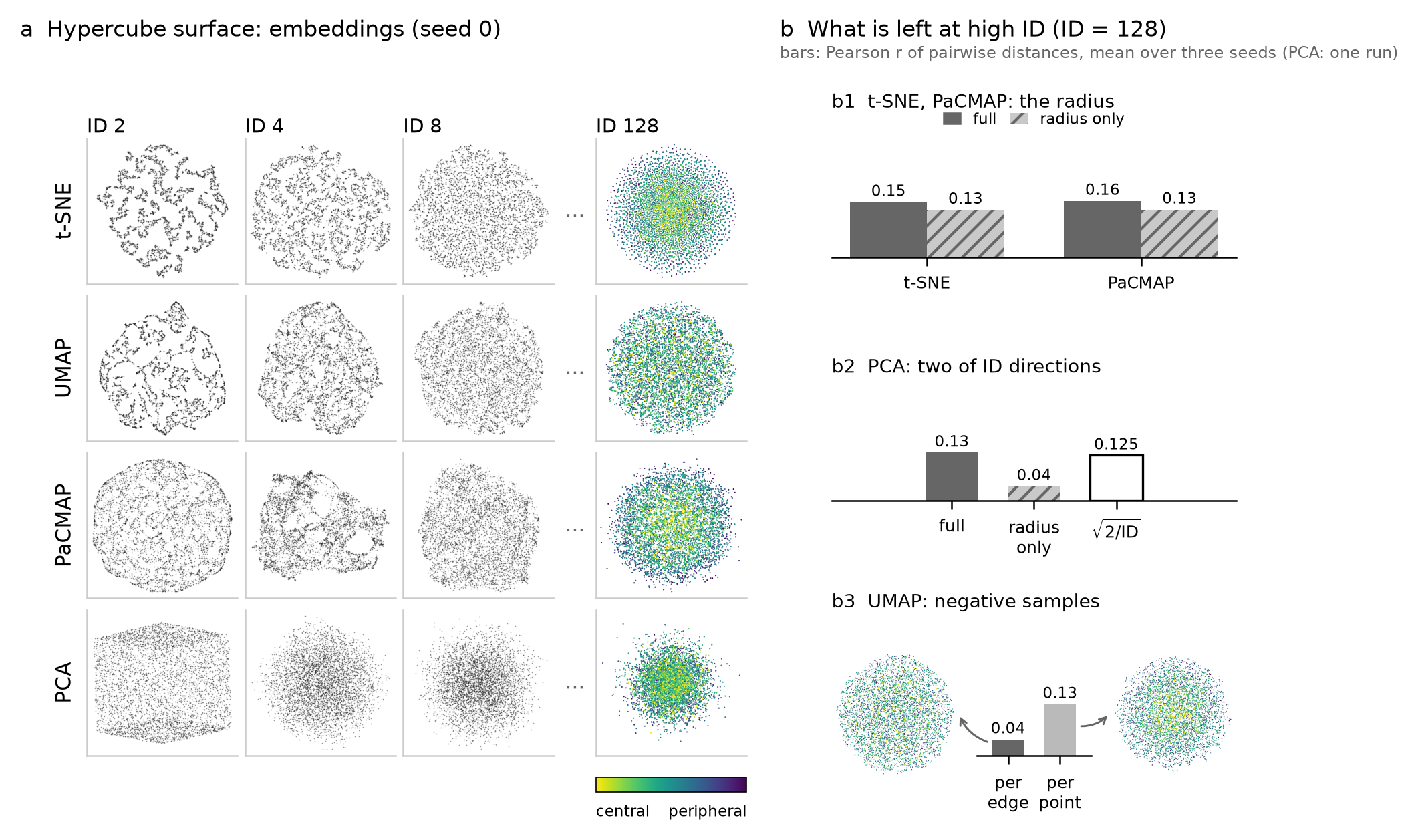}
  \caption{\textbf{Result.} The same layouts and the same kind of remaining information as on the affine subspace. \textbf{Computation.} As Figure~\ref{fig:shape_gauss}, for the hypercube surface. \textbf{Reading.} As Figure~\ref{fig:global_shape}.}
  \label{fig:shape_cube}
\end{figure}

\begin{figure}[H]
  \centering
  \includegraphics[width=\textwidth]{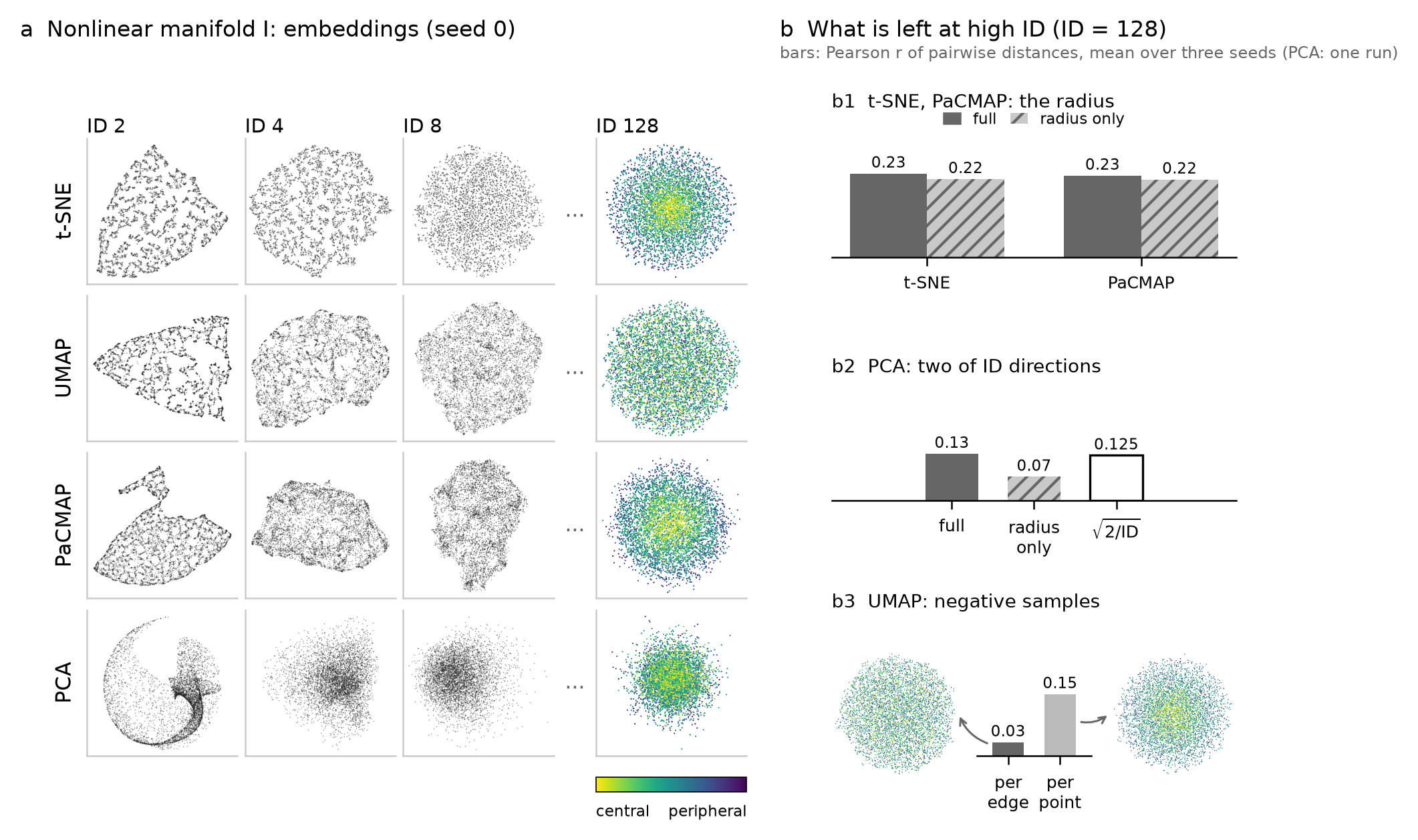}
  \caption{\textbf{Result.} The same layouts and the same kind of remaining information as on the affine subspace. \textbf{Computation.} As Figure~\ref{fig:shape_gauss}, for nonlinear manifold~I. \textbf{Reading.} As Figure~\ref{fig:global_shape}.}
  \label{fig:shape_nonlinear}
\end{figure}

\begin{figure}[H]
  \centering
  \includegraphics[width=\textwidth]{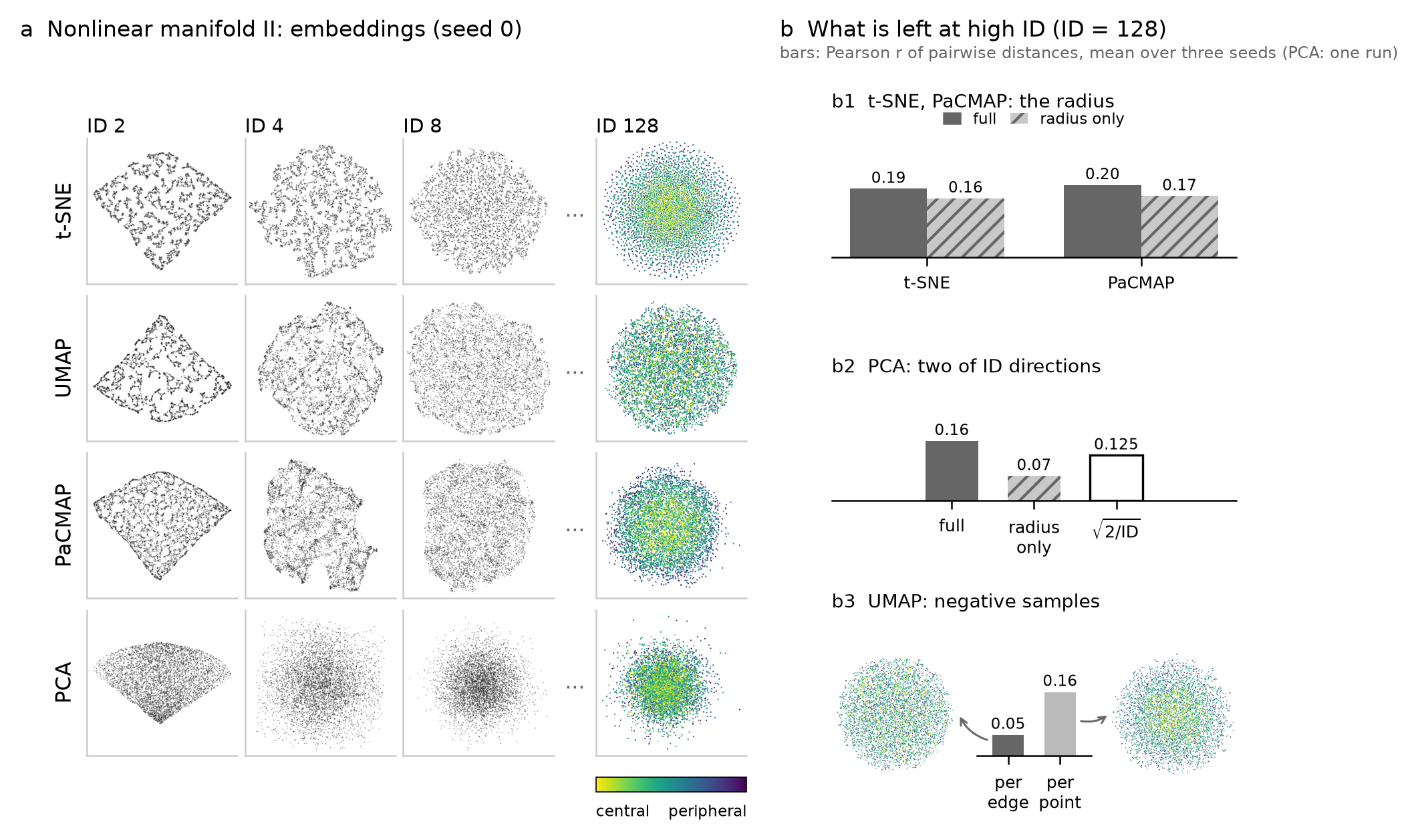}
  \caption{\textbf{Result.} The same layouts as on the affine subspace; the Pearson correlation of PCA is higher than on the other families, since its covariance has one dominant direction (Table~\ref{tab:spectrum}). \textbf{Computation.} As Figure~\ref{fig:shape_gauss}, for nonlinear manifold~II. \textbf{Reading.} As Figure~\ref{fig:global_shape}.}
  \label{fig:shape_campn}
\end{figure}

Figures~\ref{fig:shape_gauss} to~\ref{fig:shape_campn} repeat Figure~\ref{fig:global_shape} for the other five families.
On the sphere, on which all points are equally central, the radius carries nothing (Figure~\ref{fig:shape_sphere}).

\FloatBarrier

\subsection{Initialization of the NE methods}
\label{sec:appendix_disk}
\begin{table}[H]
  \centering
  \caption{\textbf{Result.} Random initialization leaves the disk and the measures unchanged: the aspect ratio is at most $1.09$ in every case, and on any family the neighbor overlap changes by at most $0.002$ and the Pearson correlation by at most $0.016$. \textbf{Computation.} t-SNE, UMAP and PaCMAP with their default initialization (PCA for t-SNE and PaCMAP, a spectral embedding of the neighbor graph for UMAP) and with random initialization, on the six families at $\mathrm{ID} = 32$, $64$ and $128$, three seeds each. Aspect ratio: $\sqrt{\lambda_1/\lambda_2}$ of the two eigenvalues of the covariance of the embedding. \textbf{Reading.} Neighbor overlap and Pearson correlation: averages over the six families and three seeds; aspect ratio: largest value of any embedding. Shown for $\mathrm{ID} = 32$ and $128$.}
  \label{tab:init}
  \begin{tabular}{llcccccc}
    \toprule
    & & \multicolumn{2}{c}{Neighbor overlap} & \multicolumn{2}{c}{Pearson} & \multicolumn{2}{c}{Aspect ratio} \\
    \cmidrule(lr){3-4} \cmidrule(lr){5-6} \cmidrule(lr){7-8}
    & ID & Default & Random & Default & Random & Default & Random \\
    \midrule
    t-SNE & $32$ & $0.116$ & $0.116$ & $0.210$ & $0.208$ & $1.06$ & $1.07$ \\
          & $128$ & $0.077$ & $0.077$ & $0.156$ & $0.156$ & $1.02$ & $1.03$ \\
    UMAP & $32$ & $0.058$ & $0.058$ & $0.127$ & $0.127$ & $1.07$ & $1.08$ \\
         & $128$ & $0.036$ & $0.036$ & $0.038$ & $0.037$ & $1.06$ & $1.04$ \\
    PaCMAP & $32$ & $0.031$ & $0.031$ & $0.210$ & $0.209$ & $1.07$ & $1.09$ \\
           & $128$ & $0.019$ & $0.018$ & $0.169$ & $0.167$ & $1.05$ & $1.04$ \\
    \bottomrule
  \end{tabular}
\end{table}
\FloatBarrier

\subsection{Steps in the neighbor graph and distances in the embedding}
\label{sec:appendix_hops}
\begin{table}[H]
  \centering
  \caption{\textbf{Result.} Points that are more steps apart in the neighbor graph are farther apart in the embedding: the mean distance increases with the number of steps in $78$ of the $78$ embeddings of UMAP, in $77$ of t-SNE and in $76$ of PaCMAP, the exceptions being the hypercube surface at $\mathrm{ID} = 2$ (t-SNE and PaCMAP) and nonlinear manifold~I at $\mathrm{ID} = 3$ (PaCMAP), where a closed or winding manifold is torn or folded. What changes with the ID is the range of this increase: the ratio is $12$ to $46$ at $\mathrm{ID} = 2$, but only $1.15$ to $1.35$ at $\mathrm{ID} = 128$, where all points are within four steps of each other. \textbf{Computation.} Symmetrized $30$-nearest-neighbor graph of the data; for $200$ randomly chosen points, the number of steps to every other point, compared with the distance of the same pairs in the embeddings (seed 0). Pairs are grouped by their number of steps, keeping only groups of at least $200$ pairs, and the mean embedding distance of each group is divided by the median embedding distance. \textbf{Reading.} Rows: mean embedding distance of pairs one step apart and of pairs farthest apart in the graph, and their ratio; ranges over the six families and the three NE methods.}
  \label{tab:hops}
  \begin{tabular}{lcccccc}
    \toprule
    ID & $2$ & $4$ & $8$ & $16$ & $32$ & $128$ \\
    \midrule
    One step & $0.05$--$0.09$ & $0.17$--$0.28$ & $0.39$--$0.51$ & $0.58$--$0.69$ & $0.71$--$0.81$ & $0.81$--$0.91$ \\
    Farthest & $1.03$--$2.50$ & $1.35$--$1.99$ & $1.20$--$1.76$ & $1.15$--$1.30$ & $1.06$--$1.31$ & $1.04$--$1.11$ \\
    Ratio & $12$--$46$ & $4.9$--$11$ & $2.4$--$4.5$ & $1.8$--$2.2$ & $1.3$--$1.9$ & $1.15$--$1.35$ \\
    \bottomrule
  \end{tabular}
\end{table}

On nonlinear manifold I at $\mathrm{ID} = 2$, which winds around once, the distances in the t-SNE and UMAP embeddings follow the number of steps (Spearman correlation $0.99$) rather than the straight-line distances in the data ($0.64$ and $0.65$), whereas those of PCA follow the straight-line distances ($0.77$) rather than the steps ($0.54$).

\FloatBarrier

\clearpage
\subsection{Pearson correlation of PCA at high ID}
\label{sec:appendix_pca_sqrt}

Section~\ref{sec:shape_limit} compares the Pearson correlation of PCA at $\mathrm{ID} = 128$ with $\sqrt{2/\mathrm{ID}}$.
We derive this value for idealized data and then describe three effects that move the measured value away from it: the distribution of the coordinates, the use of distances rather than squared distances, and the fitting of PCA to a finite sample.
Throughout, we use that the Pearson correlation over all pairs of a large sample approaches the correlation over a random pair of points.

\paragraph{Squared distances.}
Let $\Delta \in \mathbb{R}^{\mathrm{ID}}$ be the difference of a random pair of points, and assume that its coordinates $\Delta_1, \dots, \Delta_{\mathrm{ID}}$ are independent and identically distributed, with mean $0$, variance $\sigma^2$ and $v = \operatorname{Var}(\Delta_l^2)$.
PCA keeps two orthonormal directions; with $P$ the projection onto them, the squared distances in the data and in the embedding are $\lVert \Delta \rVert^2$ and $\lVert P\Delta \rVert^2$.
Since $\operatorname{Cov}(\Delta_a \Delta_b, \Delta_l^2) = 0$ unless $a = b = l$,
\begin{equation}
  \operatorname{Cov}\bigl(\lVert P\Delta \rVert^2, \lVert \Delta \rVert^2\bigr) = \sum_{l} P_{ll}\, v = 2v, \qquad \operatorname{Var}\bigl(\lVert \Delta \rVert^2\bigr) = \mathrm{ID}\, v .
\end{equation}
If the two kept directions are coordinate axes, then $\operatorname{Var}(\lVert P\Delta \rVert^2) = 2v$ and
\begin{equation}
  \operatorname{corr}\bigl(\lVert P\Delta \rVert^2, \lVert \Delta \rVert^2\bigr) = \frac{2v}{\sqrt{2v \cdot \mathrm{ID}\, v}} = \sqrt{\frac{2}{\mathrm{ID}}},
  \label{eq:pca_sqrt}
\end{equation}
the square root of the share $2\sigma^2 / (\mathrm{ID}\,\sigma^2)$ of the variance that PCA keeps.
For Gaussian data, Equation~\eqref{eq:pca_sqrt} holds for any two directions, since the coordinates in any orthonormal basis are again independent and identically distributed.

\paragraph{Distribution of the coordinates.}
For other data, Equation~\eqref{eq:pca_sqrt} needs the kept directions to be coordinate axes.
If they instead mix many coordinates, then exactly $\operatorname{Var}(\lVert P\Delta \rVert^2) = 4\sigma^4 + (\kappa - 3)\,\sigma^4 \sum_l P_{ll}^2$, where $\sum_l P_{ll}^2 \approx 4/\mathrm{ID}$ is small, so that $\operatorname{Var}(\lVert P\Delta \rVert^2) \approx 4\sigma^4$ up to a relative error of order $1/\mathrm{ID}$, and
\begin{equation}
  \operatorname{corr}\bigl(\lVert P\Delta \rVert^2, \lVert \Delta \rVert^2\bigr) \approx \sqrt{\frac{2}{\mathrm{ID}}}\,\sqrt{\frac{\kappa - 1}{2}}, \qquad \kappa = \frac{\mathbb{E}[\Delta_l^4]}{\sigma^4} .
\end{equation}
The coordinates of the affine subspace are uniform, so that $\Delta_l$, the difference of two uniform variables, has $\kappa = 2.4$, and the factor is $\sqrt{0.7} \approx 0.84$.
Since the affine subspace is isotropic, its PCA directions are set by the sampling noise and in general mix many coordinates.

\paragraph{Distances.}
The Pearson correlation of Equation~\eqref{eq:pearson} uses distances.
For Gaussian data, $\lVert \Delta \rVert^2 = \lVert P\Delta \rVert^2 + R$ with $R$ independent of $P\Delta$.
At high ID, $\lVert \Delta \rVert$ is concentrated and therefore nearly a linear function of $\lVert \Delta \rVert^2$ over the range of the data, so that
\begin{equation}
  \operatorname{corr}\bigl(\lVert P\Delta \rVert, \lVert \Delta \rVert\bigr) \approx \operatorname{corr}\bigl(\lVert P\Delta \rVert, \lVert \Delta \rVert^2\bigr) = \operatorname{corr}\bigl(\lVert P\Delta \rVert, \lVert P\Delta \rVert^2\bigr) \cdot \operatorname{corr}\bigl(\lVert P\Delta \rVert^2, \lVert \Delta \rVert^2\bigr) .
\end{equation}
In two dimensions, $\lVert P\Delta \rVert^2$ is exponentially distributed and $\lVert P\Delta \rVert$ Rayleigh distributed, which gives the first factor $\sqrt{\pi / (16 - 4\pi)} \approx 0.96$.
At low ID, $\lVert \Delta \rVert$ is less concentrated and the factor is closer to $1$.

\paragraph{Finite sample.}
PCA keeps the two directions of largest variance in the sample, not in the distribution.
For isotropic data, the eigenvalues of the sample covariance spread over $\sigma^2 (1 \pm \sqrt{\gamma})^2$ with $\gamma = \mathrm{ID}/n$ \citep{marchenko1967distribution}, and the largest ones are close to the upper edge \citep[Remark~3 of Section~5]{diaconis1984asymptotics}. For Gaussian data with variances $\lambda_1, \dots, \lambda_{\mathrm{ID}}$ along orthogonal directions, Equation~\eqref{eq:pca_sqrt} generalizes to $\operatorname{corr}(\lVert P\Delta \rVert^2, \lVert \Delta \rVert^2) = \sqrt{\sum_{\mathrm{kept}} \lambda_l^2 / \sum_{\mathrm{all}} \lambda_l^2}$, so that what counts is the share of the squared eigenvalues, not of the variance. With the two kept eigenvalues near $\sigma^2 (1 + \sqrt{\gamma})^2$ and the mean of all $\lambda_l^2$ near $\sigma^4 (1 + \gamma)$, the correlation is raised by the factor $(1 + \sqrt{\gamma})^2 / \sqrt{1 + \gamma}$, which at $\mathrm{ID} = 128$ is $1.47$ for $n = 2500$, $1.33$ for $n = 5000$ and $1.07$ for $n = 100\,000$.

\paragraph{Comparison with the measurements.}
Table~\ref{tab:pca_sqrt} compares the measured Pearson correlation of PCA at $\mathrm{ID} = 128$ from Appendix~\ref{sec:appendix_nsweep} with the product of the factors above: $\sqrt{2/\mathrm{ID}}\,(1 + \sqrt{\gamma})^2 / \sqrt{1 + \gamma} \cdot 0.96$ for the Gaussian family, and additionally $\cdot\, 0.84$ for the affine subspace.
The product reproduces the decrease with $n$ and the difference between the two families; the remaining differences are at most about $0.01$, the size of the spread of the Pearson correlation of PCA between samples.
At $\mathrm{ID} = 4$ to $32$, the measured value divided by $\sqrt{2/\mathrm{ID}}$ is $0.97$ to $1.11$ on the Gaussian family and $0.82$ to $0.97$ on the affine subspace across all $n$, in line with the factors above.
The value of $0.13$ on the affine subspace at $n = 5000$ in Section~\ref{sec:shape_limit} thus results from two opposite effects: the distribution of the coordinates and the use of distances lower it by a factor of about $0.80$, and the finite sample raises it by a factor of about $1.33$, so that the two together give about $1.07$.

\begin{table}[H]
  \centering
  \caption{\textbf{Result.} The predicted values follow the decrease of the measured values with $n$ and their lower level on the affine subspace. \textbf{Computation.} Measured: Pearson correlation of PCA at $\mathrm{ID} = 128$ from Appendix~\ref{sec:appendix_nsweep}. Predicted: product of the factors derived in this section; $\sqrt{2/\mathrm{ID}} = 0.125$. \textbf{Reading.} One column per $n$; for each family, the measured row above the predicted row.}
  \label{tab:pca_sqrt}
  \begin{tabular}{lccccc}
    \toprule
    $n$ & $2500$ & $5000$ & $10\,000$ & $20\,000$ & $100\,000$ \\
    \midrule
    Gaussian, measured & $0.169$ & $0.148$ & $0.154$ & $0.138$ & $0.132$ \\
    Gaussian, predicted & $0.175$ & $0.159$ & $0.147$ & $0.139$ & $0.128$ \\
    Affine, measured & $0.151$ & $0.131$ & $0.126$ & $0.123$ & $0.108$ \\
    Affine, predicted & $0.147$ & $0.133$ & $0.123$ & $0.116$ & $0.107$ \\
    \bottomrule
  \end{tabular}
\end{table}

\FloatBarrier

\subsection{UMAP with negative samples per point}
\label{sec:appendix_umap}
\begin{figure}[H]
  \centering
  \includegraphics[width=\textwidth]{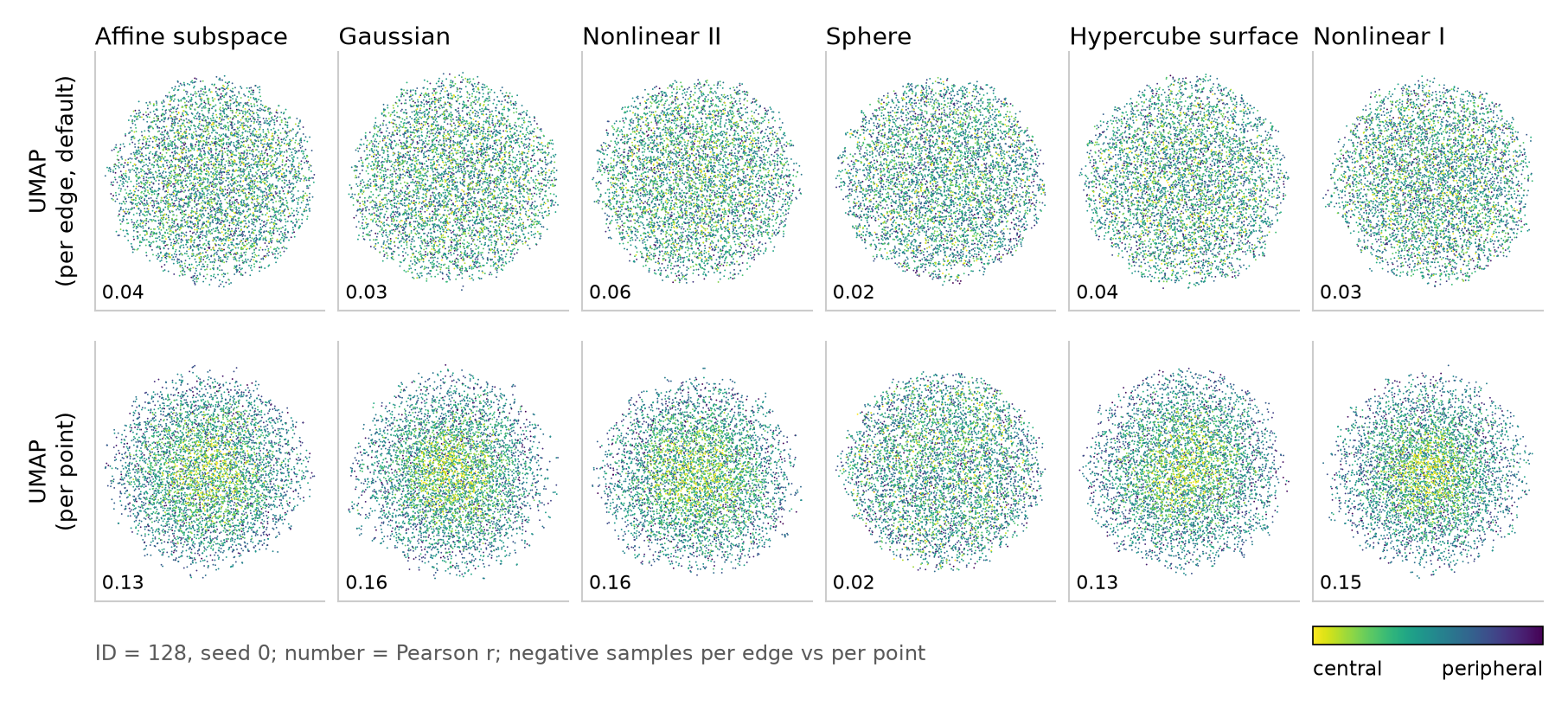}
  \caption{\textbf{Result.} With negative samples drawn per point, the central points move to the center of the embedding on every family, and the Pearson correlation rises; at $\mathrm{ID} = 128$ it is $0.11$ to $0.15$ for every $n$ of Appendix~\ref{sec:appendix_nsweep}, against $0.01$ to $0.05$ with negative samples drawn per edge. \textbf{Computation.} Our reimplementation of the optimization of UMAP, which reproduces the library in its standard form, with the same total number of negative samples drawn per edge, as in UMAP, or per point. Six families at $\mathrm{ID} = 128$, seed 0. \textbf{Reading.} Top row: per edge; bottom row: per point. Color: mean distance of each point to all other points in the data, from central (yellow) to peripheral (purple). Number: Pearson correlation of pairwise distances.}
  \label{fig:umap_decoupled}
\end{figure}
\FloatBarrier

\end{document}